\documentclass[10pt,twocolumn,letterpaper]{article}

\usepackage[pagenumbers]{cvpr}

\usepackage{xcolor}
\usepackage{soul}
\usepackage{algorithm}
\usepackage{algpseudocode}
\usepackage{graphicx}
\usepackage{booktabs}
\usepackage{multirow}
\usepackage{tabularx}
\usepackage{pifont}
\usepackage{stfloats}  

\newlength{\hpcolw}
\newcolumntype{H}{>{\centering\arraybackslash}p{\hpcolw}}
\newcommand{\hpall}[1]{\multicolumn{3}{>{\centering\arraybackslash}p{\dimexpr 3\hpcolw+4\tabcolsep\relax}}{#1}}

\usepackage{cuted}
\usepackage{currfile}
\usepackage{caption}

\usepackage[most]{tcolorbox}
\definecolor{promptframe}{RGB}{46,84,128}
\definecolor{promptback}{RGB}{246,248,251}
\definecolor{promptslot}{RGB}{190,75,0}
\newtcolorbox{promptbox}[2][]{enhanced, colback=promptback,
   colframe=promptframe, boxrule=0.5pt, arc=1.5pt, left=4pt, right=4pt,
   top=2pt, bottom=3pt, toptitle=1pt, bottomtitle=1pt,
   fonttitle=\sffamily\bfseries\footnotesize, title={#2},
   fontupper=\scriptsize, before upper={\setlength{\parskip}{2pt}}, #1}

\newcommand{\psub}[1]{\tcbsubtitle[colback=promptframe!12, coltext=black,
   fontupper=\sffamily\bfseries\scriptsize, before skip=3pt, after skip=2pt]{#1}}
\newcommand{\pslot}[1]{\textcolor{promptslot}{\ttfamily\{#1\}}}
\newcommand{\pskip}{\textcolor{gray}{[\ldots]}}
\newlist{plist}{enumerate}{1}
\setlist[plist]{label=\arabic*., leftmargin=*, itemsep=0pt, topsep=1pt, parsep=0pt}

\newcommand{\ptext}[1]{{\color{promptframe}\sffamily \small #1}}

\definecolor{linkblue}{rgb}{0.21,0.49,0.74}
\usepackage[pagebackref,breaklinks,colorlinks,allcolors=linkblue]{hyperref}

\title{MedInstructBench: Vision-Audio-Language Benchmark Towards Procedural Step Segmentation and Captioning in Medical Instructional Videos}

\author{
Zihao Chen\textsuperscript{1*}\quad
Fr{\'e}d{\'e}ric Li\textsuperscript{2*}\quad
Falco Lentzsch\textsuperscript{3}\\
Miho Ohsaki\textsuperscript{1}\quad
Marcin Grzegorzek\textsuperscript{4,2}\quad
Kimiaki Shirahama\textsuperscript{1}\\[0.6em]
\normalsize \textsuperscript{1}Doshisha University\qquad \textsuperscript{2}German Research Center for Artificial Intelligence (DFKI)\\
\normalsize \textsuperscript{3}Endo Health GmbH\qquad \textsuperscript{4}University of Luebeck\\[0.4em]
{\tt\small cyjk2101@mail4.doshisha.ac.jp, frederic.li@dfki.de}\\[0.4em]
\small \textsuperscript{*}Equal contribution
}

\begin{document}
\maketitle

\begin{strip}
\centering
\includegraphics[width=\linewidth]{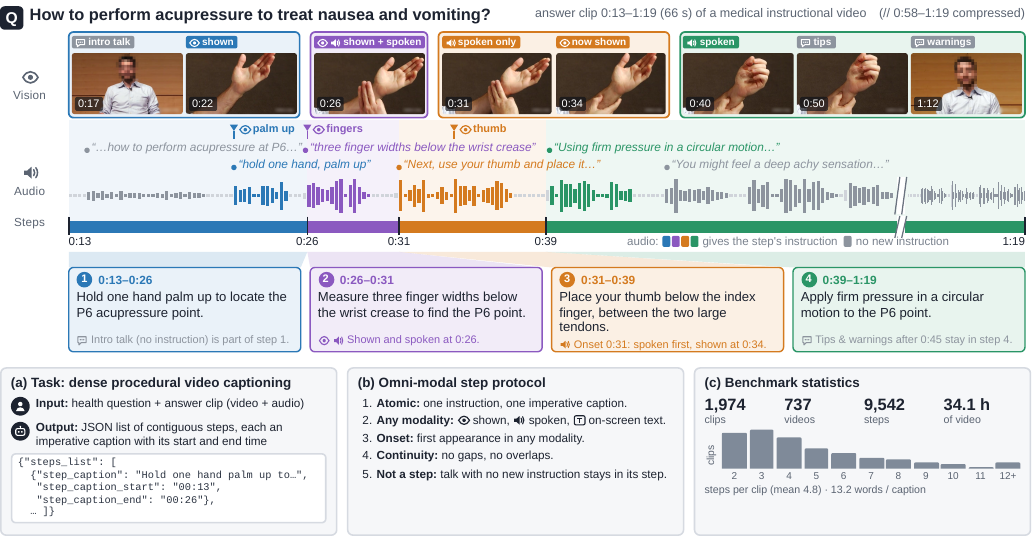}
\captionsetup{hypcap=false}
\captionof{figure}{\textbf{MedInstructBench.} We introduce a vision-audio-language benchmark for dense procedural captioning of medical instructional videos. Given a health question and the video clip that answers it, a model must segment the clip into its successive steps, each with precise start and end times and an imperative caption. Steps are defined by an explicit omni-modal protocol: a step begins at its first appearance in any modality, whether shown, spoken or written on screen.}
\captionsetup{hypcap=true}
\label{fig:\currfilebase}%
\end{strip}

\begin{abstract}

\noindent Medical instructional videos are one of the main ways to learn health-related procedures. Yet, understanding them requires more than recognizing what is shown: a procedure unfolds as a sequence of steps that may be demonstrated on screen, spoken in narration, or shown as on-screen text, each at a precise moment in time. Existing medical video benchmarks focus on answer localization or vision-only captioning, and lack both a precise, modality-aware definition of a procedural step and training data at scale.
To bridge this gap, we present MedInstructBench, a vision-audio-language benchmark for dense procedural video captioning.
We define an explicit omni-modal step protocol, covering atomic instructions, a step's onset at its first appearance in any modality, and strict temporal continuity.
Under this protocol, we build a test set of 1,974 question–clip pairs from 737 videos through a human-anchored pipeline, in which up to three human annotations per clip are fused with automatic boundary signals by an LLM, checked by an LLM judge and verified by human annotators.
We further build a training corpus of 10.4K question–clip pairs, named MedInstruct10K.
To provide a robust evaluation for our benchmark, we define a comprehensive framework with evaluation metrics measuring temporal grounding, annotation granularity and captioning quality of the models.
We evaluate baseline models based on the Qwen2.5-Omni family, leveraging our corpus for supervised fine-tuning followed by GRPO with temporal, semantic, and granularity rewards. Comparative experiments show the importance of a holistic evaluation of the models' generated outputs, and that state-of-the-art open-source omni LLMs are outperformed by our fine-tuned ones.
\end{abstract}

\section{Introduction}
\label{sec:intro}

Online videos have become one of the main sources of health information, and instructional videos in particular are widely used by patients and caregivers to learn medical procedures. For a viewer asking ``\textit{How to \ldots?}'', the most useful answer is not only \emph{where} the procedure is shown, but the sequence of steps it consists of, together with \emph{when} each step happens. Previous work for question answering on medical videos exists~\cite{medvidqa, healthvidqa}, but they localize the answer as a single temporal segment. In this work, we go one step further and address \emph{dense procedural captioning} of medical instructional videos: given a health question and the video clip answering it, a model must segment the clip into its successive instructional steps, each with precise start and end timestamps and a concise imperative caption (Figure~\ref{fig:teaser}).

\noindent Procedural step annotations exist for general domains such as cooking or household tasks~\cite{zhou2018-youcook2, tang2019-coin, zhukov2019-crosstask, afouras2023-htstep}, and dense video captioning has been extensively studied on open-domain videos~\cite{krishna2017-activitynetcaptions}, and recently extended to surgical and nursing videos within multi-task medical video benchmarks~\cite{su2026-medgrpo}. These medical benchmarks however target clinicians, derive their events from the action labels of existing expert-annotated datasets, and rely on the visual stream only. To the best of our knowledge, no benchmark provides step-level temporal annotations for general audio-visual medical instructional videos which have their own specific challenges: instructions can be conveyed both through narration and visual demonstration, demonstrated actions are often subtle (\eg hand movements or device handling), and omitting or merging steps can matter for the safe execution of a procedure. Moreover, existing procedural datasets rarely provide an explicit definition of what constitutes a step, overlooking the inherent ambiguity of dense captioning of instructional videos. This last point is not a detail. For instance, whether ``\textit{Stand up while squeezing your shoulder blades together}'' forms one step or two is a matter of convention, and the granularity of the steps is inherently ambiguous. Standard dense captioning metrics commonly assume a single reference granularity~\cite{krishna2017-activitynetcaptions, fujita2020-soda}, which can lead to a valid but coarser segmentation to be penalised in the same way as an incorrect one. Additionally, caption similarity metrics computed on matched segments can be inflated by oversegmentation. A meaningful evaluation must therefore jointly assess temporal grounding, step granularity and captioning quality.

\noindent Finally, while recent omni large language models (LLMs) such as Qwen2.5-Omni~\cite{qwen2.5-omni} jointly process audio and video, temporal grounding models are mostly video-only~\cite{guo2025-trace} or trained on open-domain audio-visual captions~\cite{chen2025-chronusomni, yao2026-timechat}, so their ability to segment and caption medical procedures remains unknown.

\noindent To address these gaps, we make the following contributions:
\begin{itemize}
\item We introduce \textit{MedInstructBench}, a vision-audio-language benchmark for dense procedural captioning of medical instructional videos. It contains {1,974} question--clip pairs from 737 videos, annotated under an explicit omni-modal step protocol (atomic instructions, step onset at the first appearance in any modality, temporal continuity) through a human-anchored pipeline: human annotations anchor the steps, LLMs refine and caption them under LLM-as-a-judge quality control, and human annotators verify the result. We further provide \textit{MedInstruct10K}, a training corpus of 10.4K question--clip pairs from {3,548} videos.
\item We propose a framework evaluating models for dense captioning of medical instructional videos that measures temporal step boundary precision, step granularity, and captioning similarity.
\item We train reference models from the Qwen2.5-Omni family (3B and 7B) with supervised fine-tuning followed by Group Relative Policy Optimisation (GRPO)~\cite{grpo}, using rewards that mirror the three evaluation dimensions.
\item We benchmark various zero-shot state-of-the-art baselines. Our comparative study shows the importance of considering multiple metrics for an accurate evaluation of model performances, and that our fine-tuned models rank first in temporal capabilities and among the top across the two other dimensions.
\end{itemize}

\section{Related Work}
\label{sec:related_work}

\noindent\textbf{Procedural video datasets and dense captioning benchmarks.}
Dense video captioning, i.e. jointly localising and describing all events of a video, was popularised by ActivityNet Captions~\cite{krishna2017-activitynetcaptions} on open-domain videos. Instructional videos have been studied through datasets annotating procedural steps with temporal boundaries, mostly in the cooking and household domains, such as YouCook2~\cite{zhou2018-youcook2}, CrossTask~\cite{zhukov2019-crosstask} and COIN~\cite{tang2019-coin}, and at larger scale through narrated videos from HowTo100M~\cite{miech2019-howto100m}, \eg HT-Step~\cite{afouras2023-htstep}. However, these datasets define steps implicitly, through task-specific step vocabularies or annotator judgement, and do not provide an explicit protocol for step granularity. In the medical domain, MedVidQA~\cite{medvidqa} and HealthVidQA~\cite{healthvidqa} introduced instructional video question answering, where the answer to a health question is localised as a single temporal segment of a video. Beyond question answering, medical video understanding has mostly focused on surgical videos, \eg phase recognition and action triplets in laparoscopic surgery~\cite{twinanda2017-cholec80, nwoye2022-cholect50}, and on nursing procedures~\cite{hu2023-nurvid}. MedVidBench~\cite{su2026-medgrpo} unifies eight such surgical and nursing datasets into a multi-task benchmark covering dense video captioning and temporal action grounding, converting existing expert labels into instruction–answer pairs via LLMs. These videos show procedures performed by professionals for a clinical audience, and their events follow the label vocabulary of each source dataset rather than an explicit step definition. To the best of our knowledge, no existing benchmark provides step-level temporal annotations and captions for general medical instructional videos, nor training data at scale for this task.

\noindent\textbf{Evaluation of dense video captioning.}
Dense video captioning is commonly evaluated by matching predicted and reference events at several temporal IoU thresholds and computing captioning metrics such as BLEU~\cite{bleu}, METEOR or CIDEr on the matched pairs~\cite{krishna2017-activitynetcaptions}. SODA~\cite{fujita2020-soda} instead aligns predicted and reference event sequences while preserving their temporal order, which penalises redundant predictions. However, temporal grounding is typically measured with IoU or recall at IoU thresholds, and step localisation benchmarks report frame-level or segment-level accuracy against a single reference segmentation~\cite{medvidqa, healthvidqa}. These metrics assume one reference granularity: a coarser but valid segmentation is penalised like an incorrect one, while caption metrics computed on matched events can be inflated by oversegmentation. Some benchmarks mitigate annotation subjectivity by providing several references per video~\cite{krishna2017-activitynetcaptions}, which is however costly to collect. Our evaluation framework instead makes granularity an explicit dimension of the evaluation, by complementing IoU with granularity-tolerant temporal metrics and step-count differences.

\noindent\textbf{Temporal grounding and dense captioning with video and omni LLMs.}
Early dense captioning models combined event proposals with caption generation, and later end-to-end approaches such as PDVC~\cite{wang2021-pdvc} and Vid2Seq~\cite{yang2023-vid2seq} predicted events and captions jointly. Video LLMs have since been adapted to temporal tasks by encoding timestamps in the input or output, as in TimeChat~\cite{ren2024-timechat} and VTimeLLM~\cite{huang2024-vtimellm}, while TRACE~\cite{guo2025-trace} models a video as a sequence of events with dedicated time and score heads. While these models mostly rely on the visual stream only, audio-visual temporal understanding has been explored by ChronusOmni~\cite{chen2025-chronusomni}, which interleaves explicit timestamp tokens with audio and visual tokens, and TimeChat-Captioner~\cite{yao2026-timechat}, which fine-tunes Qwen2.5-Omni~\cite{qwen2.5-omni} for time-aware, script-like captions of open-domain videos. Following the success of reinforcement learning with verifiable rewards for LLM reasoning~\cite{grpo}, GRPO has been applied to temporal video grounding with IoU-based rewards~\cite{time-r1, li2025-videochatr1} and to dense captioning~\cite{yao2026-timechat}. In the medical domain, MedGRPO~\cite{su2026-medgrpo} applies GRPO to Qwen2.5-VL across surgical and nursing tasks, normalising rewards across datasets to stabilise multi-task training and scoring captions with an LLM judge. We build upon this line of work and design rewards jointly targeting temporal accuracy, captioning quality and step granularity, applied to omni models for medical procedural videos.

\section{MedInstructBench}
\label{sec:benchmark}

\subsection{Task definition}
\label{subsec:task}

Given a health question $q$ and the clip $v=[t_v^{s},t_v^{e}]$ of a medical instructional video that answers it, with both its visual and audio streams, \emph{dense procedural video captioning} asks a model to segment the clip into the successive steps of the procedure and to caption each step (Fig.~\ref{fig:teaser}a). The output is an ordered list $P_v=\big((a_v^{(k)},b_v^{(k)},c_v^{(k)})\big)_{1\leqslant k\leqslant n_v}$, where $[a_v^{(k)},b_v^{(k)}]$ is the time span of step $k$ and $c_v^{(k)}$ a one-sentence imperative caption. Unlike open-domain dense video captioning~\cite{krishna2017-activitynetcaptions}, where events may overlap and background is left unlabelled, the steps of a procedure tile the clip:
\begin{equation}
a_v^{(1)}=t_v^{s},\qquad b_v^{(k)}=a_v^{(k+1)}\;\;(1\leqslant k<n_v),\qquad b_v^{(n_v)}=t_v^{e}.
\label{eq:continuity}
\end{equation}
A prediction is therefore fully determined by its $n_v-1$ interior boundaries and its $n_v$ captions. The number of steps is not given: the model must also choose the granularity, which our evaluation measures explicitly (Sec.~\ref{subsec:eval}). Timestamps refer to the full video (MM:SS), and the output is a JSON list of steps, each with its caption, start and end time (Fig.~\ref{fig:teaser}a).

\noindent\textbf{Omni-modal step protocol.}
Which spans of a procedure form a step is a matter of convention, and existing procedural datasets leave it to task-specific step vocabularies or annotator judgement~\cite{zhou2018-youcook2, tang2019-coin, afouras2023-htstep}. We instead define a step explicitly as \emph{one instruction of the procedure, which directs a single sub-goal and can be stated as a single imperative sentence}, and fix its extent with five rules (Fig.~\ref{fig:teaser}b):
\begin{enumerate}[label=(\roman*),leftmargin=*,itemsep=0pt,topsep=2pt]
    \item \textbf{Atomicity.} Actions that would each need their own imperative sentence are separate steps, even when brief or closely related. The same action on another body side or item (the other arm, the next strap) is a new step, whereas uninterrupted repetitions of an identical action (breathing cycles, a run of compressions) form one step.
    \item \textbf{Any modality.} An instruction is a step whether it is performed on screen, spoken in the narration or shown as on-screen text.
    \item \textbf{Onset.} A step begins at its first appearance in any modality, whichever comes first, and ends where the next step begins.
    \item \textbf{Continuity.} Steps tile the clip without gaps or overlaps (Eq.~\ref{eq:continuity}).
    \item \textbf{Non-steps.} Speech or text that gives no new instruction (explanations, reasons, tips, warnings, conditions, or parameters such as a duration or a number of repetitions) belongs to the step it refers to; content unrelated to any action, such as a greeting or an introduction, belongs to the following step (to the last step at the end of the clip).
\end{enumerate}
Rules (ii) and (iii) make the task inherently omni-modal. Narrators of medical instructional videos often announce a step before demonstrating it, demonstrate it while speaking, or convey it by narration alone, so neither stream on its own determines the boundaries. In Fig.~\ref{fig:teaser}, step~3 is spoken at 0:31 but only shown at 0:34, so its onset is 0:31, while the introduction, tips and warnings of the clip carry no new instruction and remain inside steps~1 and~4.

\subsection{Data curation}
\label{subsec:curation}

\begin{figure*}
\centering
\includegraphics[width=\linewidth]{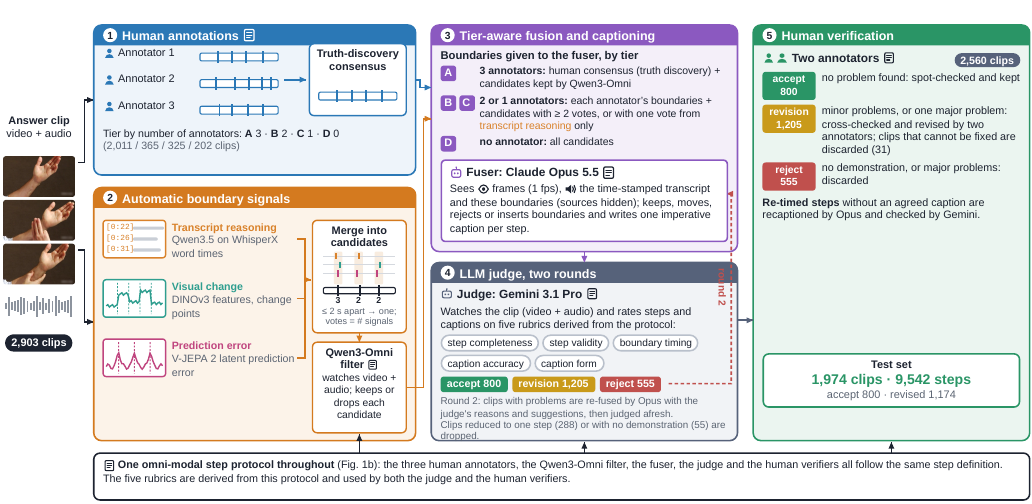}
\captionsetup{hypcap=false}
\captionof{figure}{\textbf{Human-anchored benchmark construction pipeline.} Human annotations (\ding{172}) anchor the steps, automatic boundary signals (\ding{173}) recover transitions the annotators missed, Claude Opus~5.5 fuses them and captions each step (\ding{174}), Gemini~3.1~Pro judges the result in two rounds (\ding{175}), and two annotators verify it (\ding{176}). Every stage follows the step protocol of Fig.~\ref{fig:teaser}b.}
\captionsetup{hypcap=true}
\label{fig:pipeline}%
\end{figure*}

We build the test set from MedVidQA~\cite{medvidqa}, which pairs health questions with the answer clips of YouTube instructional videos. Starting from 2,903 question--clip pairs, we follow a \emph{human-anchored} pipeline (Fig.~\ref{fig:pipeline}): human annotations provide the anchors, models extend and check them under the same step protocol, and human annotators verify the result. Prompts, model implementation and benchmark statistics are detailed in Supplementary Material~\ref{suppl:curation}.

\noindent\textbf{Human anchors (\ding{172}).}
Each clip was annotated by up to three annotators following the step protocol. Clips are grouped into tiers A to D by their number of annotators (three to none), and the three annotations of tier-A clips (69\% of the clips) are merged into a consensus by our proposed truth discovery method.

\noindent\textbf{Automatic boundary signals (\ding{173}).}
Human boundaries are precise but can miss steps. To recover missed transitions, three complementary signals propose boundaries: LLM reasoning on the word-timestamped transcript~\cite{bain2023-whisperx}, visual change in DINOv3~\cite{simeoni2025-dinov3} features, and the latent prediction error of V-JEPA~2~\cite{assran2025-vjepa2}, following event segmentation theory~\cite{zacks2007-eventperception, wang2023coseg}. Boundaries from different signals within 2\,s are merged into candidates, each voted by its supporting signals, and Qwen3-Omni~\cite{xu2025-qwen3omni} keeps or drops each candidate after watching the clip with its audio.

\noindent\textbf{Tier-aware fusion and captioning (\ding{174}).}
The boundaries given to the fuser, Claude Opus~5.5, depend on the available human evidence: tier-A clips receive the human consensus with the candidates kept by Qwen3-Omni, tier-B and C clips the boundaries of every annotator with the best-supported candidates, and only tier-D clips all candidates. The fuser sees the frames and time-stamped transcript of the clip and the boundary times without their sources; it keeps, moves, rejects or inserts boundaries according to the protocol and writes one imperative caption per step.

\noindent\textbf{LLM judge (\ding{175}).}
Gemini~3.1~Pro, a model independent of the fuser, watches each clip with its audio and rates its steps and captions on five rubrics derived from the protocol: step completeness, step validity, boundary timing, caption accuracy and caption form. Clips with problems are re-fused with the judge's reasons and suggestions, then judged afresh. Clips reduced to a single step or without any demonstration of the procedure are discarded, leaving 2,560 clips with a verdict of accept, revision or reject.

\noindent\textbf{Human verification (\ding{176}).}
Two additional disjoint annotators verify the clips on the same five rubrics. Accepted clips are spot-checked and kept; clips marked for revision are cross-checked and revised, and those that cannot be fixed are discarded; rejected clips are discarded. Re-timed steps without an agreed caption are recaptioned by Opus 5.5 and checked by Gemini 3.1 Pro.

\noindent The final test set contains 1,974 clips from 737 videos, with 9,542 steps (Fig.~\ref{fig:teaser}c). It is human-anchored at both ends: 76\% of its clips build on three human annotations, and 59\% (1,174 clips) were revised by human annotators.

\subsection{Evaluation framework}
\label{subsec:eval}
To take into account the inherent subjectivity of dense instructional video captioning (e.g. \textit{[0:00-0:05: "Place one crutch below the left arm"; 0:05-0:10: "Place the other crutch below the right arm"]} and \textit{[0:00-0:10: "Place crutches below both arms"]} are semantically and temporally equivalent), a robust evaluation must consider temporal accuracy, step granularity and caption accuracy. For a video clip $v$, given a list of $n_v$ predicted steps $P_v=\big((a_{v}^{(k)},b_{v}^{(k)},c_{v}^{(k)})\big)_{1\leqslant k \leqslant n_{v}}$ and $m_v$ ground truth (GT) steps $G_v=\big((\bar a_{v}^{(k)}, \bar b_{v}^{(k)}, \bar c_{v}^{(k)})\big)_{1\leqslant k \leqslant m_{v}}$, we first determine a matching $\mathcal{M}_v \subset \{1, 2, ..., n_{v}\} \times \{1, 2, ..., m_{v}\}$ where $\vert \mathcal{M}_v\vert = min(n_{v},m_{v})$ using the Hungarian algorithm \cite{hungarian} on the pairwise BERTScore \cite{bertscore} similarities between predicted and GT captions $c_{v}^{(i)}$ and $\bar c_{v}^{(j)}$. We then compute the following metrics:

\noindent \textbf{Temporal grounding:} we compute the average Intersection over Union (IoU) of all matched steps of each clip, averaged over all $N$ clips as
\begin{equation}
IoU=\frac{1}{N}\sum_{v=1}^{N}\frac{1}{|\mathcal{M}_v|}\sum_{(i,j)\in\mathcal{M}_v} \frac{\big|[a_{v}^{(i)}, b_{v}^{(i)}]\cap [\bar a_{v}^{(j)}, \bar b_{v}^{(j)}]\big|}{\big|[a_{v}^{(i)}, b_{v}^{(i)}]\cup [\bar a_{v}^{(j)}, \bar b_{v}^{(j)}]\big|}
\end{equation}
Because the IoU may be biased by differences in granularity of annotations (e.g. $IoU=0.5$ only in the example provided above), we introduce a relaxed version that we refer to as the \textit{merged IoU (mIoU)}. For each clip $v$, we denote $R_v$ and $F_v$ as the reference and fine-grained lists with the lowest and highest number of steps among $P_v$ and $G_v$. The steps of $F_v$ are partitioned, in temporal order, into $|R_v|$ contiguous groups containing adjacent steps merged together, with each group containing at least one step of $F_v$. Among all possible partitions, the one maximising the mean IoU between each step of $R_v$ and its merged counterpart is determined by dynamic programming and selected. In the case where $n_v=m_v$, the average IoU after sequentially matching steps of $G_v$ and $P_v$ is computed instead. All clip-wise merged IoUs are then averaged across all $N$ clips. The pseudo-code of the merged IoU is provided in Supplementary Material~\ref{suppl:eval_metrics}. Since IoU may mismatch steps of different granularity and mIoU merge unrelated steps together, IoU and mIoU respectively provide a pessimistic and optimistic assessment of the models' temporal grounding capabilities.

\noindent We finally introduce a metric to evaluate the precision of the estimated step boundaries that we refer to as the Boundary Jaccard score with tolerance $\tau$ ($J_\tau$). Leveraging the fact that $b_v^{(i)}=a_v^{(i+1)}$ and $\bar b_v^{(i)}= \bar a_v^{(i+1)}$ for dense video captioning (i.e. consecutive steps are contiguous in time), each list of steps is represented by its $n_v+1$ or $m_v+1$ boundaries, i.e. the start of the first step and the end of every step. Boundaries from both lists are sequentially paired together without replacement whenever they are within $\tau$ seconds of each other. Denoting $X_\tau^{(v)}$ as the set of paired boundaries within tolerance $\tau$ for clip $v$, we compute $J_\tau$ as
\begin{equation}
J_\tau = \frac{1}{N} \sum_{v=1}^{N} \frac{|X_\tau^{(v)}|}{(n_v+1)+(m_v+1)-|X_\tau^{(v)}|}
\end{equation}
The pseudo-code of $J_\tau$ is provided in Supplementary Material~\ref{suppl:eval_metrics}. In our study, we provide Boundary Jaccard scores for $\tau \in \{1,3\}$ seconds.

\noindent \textbf{Step granularity:} we compute the average difference and absolute difference between number of predicted and GT steps, respectively defined as $\Delta=\frac{1}{N}\sum_{v=1}^{N}(n_v-m_v)$ and $\Delta_a=\frac{1}{N}\sum_{v=1}^{N}|n_v-m_v|$. The closer to zero $\Delta$ and $\Delta_a$ are, the more similar granularity levels between prediction and GT are. $\Delta>0$ and $\Delta<0$ indicate that the prediction is oversegmented and undersegmented on average, respectively.

\noindent \textbf{Captioning quality:} we evaluate semantic similarity between the predicted and GT step captions matched by Hungarian algorithm using BLEU-4 \cite{bleu} and ROUGE-L \cite{rouge} as n-gram-based metrics, and BERTScore F1 with RoBERTA-large \cite{bertscore} as embedding-based metric. For each metric, scores are averaged over the matched steps $\mathcal{M}_v$ of each clip, then over all clips, i.e. for $\Psi \in \{\text{BLEU-4}, \text{ROUGE-L}, \text{BERTScore}\}$, $\Psi_{global} = \frac{1}{N} \sum_{v=1}^{N} \frac{1}{\vert\mathcal{M}_v\vert}\sum_{(i,j)\in \mathcal{M}_v}\Psi(c_v^{(i)},\bar c_v^{(j)})$

\noindent Any sample whose output fails to parse or that produces an empty output leads to all temporal and captioning metrics being set to zero and $n_v$ in granularity metrics set to zero for this sample.
\section{Training framework}
\label{sec:training}

\begin{figure*}
\centering
\includegraphics[width=0.97\linewidth]{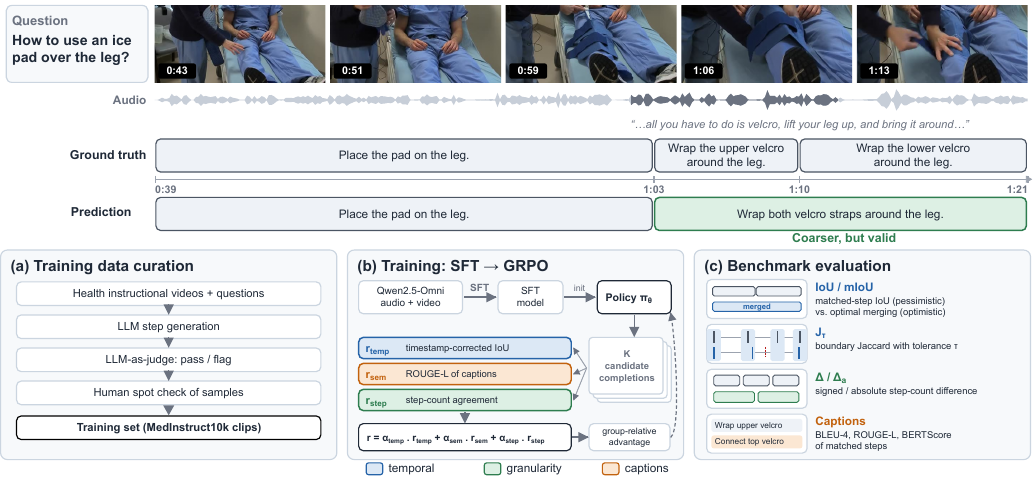}
\captionsetup{hypcap=false}
\captionof{figure}{Overview of the proposed training framework and benchmark evaluation. (a) Annotations for samples from the HealthVidQA dataset are generated with state-of-the-art closed-source omni models (Gemini3.1Pro) and quality controlled by LLM-as-a-judge (GPT4o) followed by human review; (b) Models from the Qwen2.5-Omni family (3B and 7B) undergo SFT and GRPO training with temporal, granularity and captioning rewards; (c) Models are evaluated on the \textit{MedInstructBench} benchmark with metrics measuring temporal accuracy, granularity and captioning similarities.}
\captionsetup{hypcap=true}
\label{fig:training}%
\end{figure*}

To train omni models for dense procedural captioning of instructional videos and evaluate on our proposed benchmark, we adopt a sequential fine-tuning procedure based on an initial supervised fine-tuning step, followed by fine-tuning with reinforcement learning using GRPO \cite{grpo} with reward characterising temporal grounding, granularity and captioning quality of the trained models, as shown in Figure~\ref{fig:training}. For this purpose, we leverage the Qwen2.5-Omni family of models \cite{qwen2.5-omni}, more specifically in sizes 3B and 7B parameters.

\subsection{Supervised fine-tuning}
We first train our models using a standard supervised fine-tuning (SFT) strategy using the {10.4k} samples of the \textit{MedInstruct10k} training set, with a standard next token prediction objective. Low-rank adaptation (LoRA) \cite{lora} is applied on all layers of the LLM and audio encoder, while keeping the video tower and audio projector frozen. This step allows the models to acquire preliminary knowledge about the target downstream task, and learn the required output format. A list of all training hyper-parameters (including prompt) is provided in Supplementary Material \ref{suppl:sft_parameters}.

\subsection{Reinforcement learning}
We apply reinforcement learning with GRPO to directly optimise the temporal, granularity and semantic alignment of our models. GRPO optimises a policy model $\pi_\theta$ using a group advantage calculated from $K$ candidate completions $O_q=\{o_1, o_2, ..., o_K\}$, sampled using the current policy $\pi_{\theta, old}$ for each input training sample $q$. More specifically given a reward function $r$ producing group rewards $R_q=\{r_1, r_2, ..., r_K\}$, the advantage for sample $o_k$ is computed as $A_k=\frac{r_k-\mu_q}{\sigma_q}$, where $\mu_q$ and $\sigma_q$ are respectively the mean and standard-deviation of $R_q$. The policy model $\pi_\theta$ is then trained using the following objective~\cite{time-r1}:

\begin{equation}
\mathcal{J}_{GRPO} = \mathbb{E}\Big[\frac{1}{K} \sum_{k=1}^{K}\frac{\pi_\theta(o_k|q)}{\pi_{\theta,old}(o_k|q)}A_k-\beta KL\left(\pi_\theta, \pi_{ref}\right)\Big]
\end{equation}

\noindent where $\pi_{ref}$ is a reference model used to anchor the policy model during training via Kullback-Leibler divergence $KL$, and $\beta>0$ the KL scaling factor.

\noindent We define a reward function $r$ characterising the alignment of the sampled candidates with the GT in terms of temporal, semantic and step granularity. For temporal alignment, we first define a timestamp correction factor drawing inspiration from Wang et al. \cite{time-r1} to penalise the IoU between two steps whose boundary timestamps are too far apart. For a clip $v$ with predicted steps $P_v=((a_{v}^{(k)},b_{v}^{(k)},c_{v}^{(k)}))_{1\leqslant k \leqslant n_{v}}$ GT steps $G_v=((\bar a_{v}^{(k)}, \bar b_{v}^{(k)}, \bar c_{v}^{(k)}))_{1\leqslant k \leqslant m_{v}}$, we compute the timestamp-corrected IoU between predicted step $i$ and GT step $j$ as $tIoU(i,j) = \exp(-\lambda \frac{|a_v^{(i)}-\bar a_v^{(j)}|}{t_v}) \exp(-\lambda \frac{|b_v^{(i)}-\bar b_v^{(j)}|}{t_v}) IoU(i,j)$ with $t_v$ clip length of $v$, and $\lambda>0$ a manually tuned decay hyper-parameter. We then align predicted and GT steps with the Hungarian algorithm on the pairwise $tIoU(i,j)$ to obtain a temporal match $\mathcal{M}_{v,tIoU} \subset \{1, 2, ..., n_{v}\} \times \{1, 2, ..., m_{v}\}$ where $\vert \mathcal{M}_{v,tIoU}\vert = \min(n_{v},m_{v})$. The temporal reward term for sample $v$ is finally defined as:

\begin{equation}
r_{temp}=\frac{1}{|\mathcal{M}_{v,tIoU}|} \sum_{(i,j) \in \mathcal{M}_{v,tIoU}} tIoU(i,j)
\end{equation}

\noindent We similarly define a semantic reward term for sample $v$ as the mean ROUGE-L scores between matched predicted and GT steps by Hungarian matching on ROUGE-L scores $\mathcal{M}_{v,sem}$:

\begin{equation}
r_{sem}=\frac{1}{|\mathcal{M}_{v,sem}|} \sum_{(i,j) \in \mathcal{M}_{v,sem}} \text{ROUGE-L}(c_v^{(i)},\bar c_v^{(j)})
\end{equation}

\noindent A granularity reward for sample $v$ penalising different step counts between prediction and GT is also defined as follows:

\begin{equation}
r_{step}= \exp(-\mu \frac{|n_v-m_v|}{m_v})
\end{equation}

\noindent with $\mu>0$ decay-rate which is a manually-tuned hyper-parameter. The reward function is finally defined as a weighted sum of all aforementioned reward terms:

\begin{equation}
r= \alpha_{temp} \cdot r_{temp} + \alpha_{sem} \cdot r_{sem} + \alpha_{step} \cdot r_{step}
\end{equation}

\noindent with $\alpha_{temp}, \alpha_{sem}, \alpha_{step} >0$ manually tuned hyper-parameters. Unparsable samples are assigned with a reward of zero. In our experiments, we set $\alpha_{temp}=0.7$, $\alpha_{sem}=0.2$ and $\alpha_{step}=0.1$, $\pi_{ref}$ and the initial policy to the model obtained after SFT, and apply LoRA to all layers of the LLM with video and audio towers frozen. A list of all additional GRPO training hyper-parameters is provided in Supplementary Material \ref{suppl:grpo_parameters}.
\section{Experiments}
\label{sec:experiments}

\subsection{Baselines}
We compare the Qwen2.5-Omni models fine-tuned on our benchmark to the following open-source, training-free baselines, whose detailed hyper-parameters are provided in Supplementary Material \ref{suppl:baseline_parameters}:
\begin{itemize}
    \item The base \textbf{untrained Qwen2.5-Omni} models used in a zero-shot manner.
    \item A two-stage \textbf{cascade approach} consisting in first extracting a timestamped transcript from the audio track of the video sample using the WhisperX large-v3 ASR model~\cite{bain2023-whisperx}, followed by querying a LLM to estimate step boundaries and caption steps. We experiment with Qwen2.5-7B-Instruct~\cite{qwen25-technicalreport} and Qwen3-32B (thinking mode disabled)~\cite{qwen3-technicalreport}.
    \item \textbf{TRACE}~\cite{guo2025-trace}: a video-only 7B LLM for temporal grounding that models a video as a sequence of events, each predicted from the previous ones.
    \item \textbf{ChronusOmni}~\cite{chen2025-chronusomni}: an audio-visual 7B LLM for temporal understanding, that interleaves explicit text timestamp tokens between the audio and visual tokens at each time unit.
    \item \textbf{TimeChat-Captioner}~\cite{yao2026-timechat}: a Qwen2.5-Omni-7B model trained with SFT and GRPO for dense video captioning on a synthetically generated dataset containing high-quality, "script-like" captions.
    \item \textbf{MedGRPO}~\cite{su2026-medgrpo}: a video-only Qwen2.5-VL-7B model trained with SFT and multi-task GRPO on surgical and nursing videos, including dense video captioning and temporal action grounding tasks.

\end{itemize}

\subsection{Experimental results}
The comparative performances of our trained models and the training-free baselines using the metrics presented in Section \ref{subsec:eval} are presented in Table \ref{tab:main_results}. The results indicate that our proposed training paradigm leads to performance improvement across temporal and captioning metrics, with SFT notably improving downstream task performances compared to the base model, and GRPO providing an improvement compared to the SFT-trained model. Our Qwen2.5-Omni-7B model trained with SFT and GRPO tops all temporal grounding metrics, while reaching top performances in terms of captioning accuracy. All training-free baselines from the literature yield performances far below the fine-tuned models on temporal metrics, indicating the importance of specialised fine-tuning when dealing with tasks related to a specific application domain (e.g. dense captioning of medical instructional videos).

\begin{table*}[!h]
\centering
\caption{Results on the \textit{MedInstructBench} (1{,}974 clips). Input modalities: T = ASR transcript (text), V = video, A+V = audio and video.}
\label{tab:main_results}
\resizebox{\linewidth}{!}{%
\begin{tabular}{lc cccc cc ccc}
\toprule
 & & \multicolumn{4}{c}{Temporal} & \multicolumn{2}{c}{Granularity} & \multicolumn{3}{c}{Captioning} \\
\cmidrule(lr){3-6} \cmidrule(lr){7-8} \cmidrule(lr){9-11}
Method & Input & IoU $\uparrow$ & mIoU $\uparrow$ & $J_{1}$ $\uparrow$ & $J_{3}$ $\uparrow$
 & $\Delta$ $\rightarrow 0$ & $\Delta_a$ $\downarrow$ & BLEU-4 $\uparrow$ & ROUGE-L $\uparrow$ & BERTScore $\uparrow$ \\
\midrule
Qwen2.5-Omni-3B (zero-shot) & A+V & 0.1994 & 0.2173 & 0.1612 & 0.2265 & $-$3.3987 & 3.6277 & 0.0907 & 0.2924 & 0.6715 \\
Qwen2.5-Omni-7B (zero-shot) & A+V & 0.1183 & 0.2918 & 0.1772 & 0.2720 & +0.6302 & 2.9554 & 0.0717 & 0.3055 & 0.7985 \\
\midrule
Cascade ASR + Qwen2.5-7B-Instruct & T & 0.3137 & 0.6717 & 0.3443 & 0.4455 & +4.5167 & 4.7011 & 0.1554 & 0.4481 & \textbf{0.9264} \\
Cascade ASR + Qwen3-32B & T & 0.3476 & 0.6770 & 0.3752 & 0.4662 & +4.0800 & 4.4215 & \textbf{0.1859} & \textbf{0.4786} & \textbf{0.9264} \\
TRACE (7B)~\cite{guo2025-trace} & V & 0.2109 & 0.7018 & 0.3334 & 0.3947 & $-$1.5633 & 3.1297 & 0.0355 & 0.2390 & 0.8923 \\
ChronusOmni (7B)~\cite{chen2025-chronusomni} & A+V & 0.2807 & 0.6579 & 0.4291 & 0.5109 & \textbf{$-$0.3506} & 1.9929 & 0.0189 & 0.1610 & 0.8643 \\
TimeChat-Captioner (7B)~\cite{yao2026-timechat} & A+V & 0.3096 & 0.5823 & 0.3463 & 0.4446 & +5.5274 & 6.3440 & 0.0233 & 0.1833 & 0.8786 \\
MedGRPO (7B)~\cite{su2026-medgrpo} & V & 0.2648 & 0.7994 & 0.3862 & 0.4264 & $-$3.0871 & 3.1074 & 0.0250 & 0.1946 & 0.8804 \\
\midrule
Qwen2.5-Omni-3B SFT (Ours) & A+V & 0.4315 & 0.6979 & 0.4273 & 0.5461 & $-$1.2057 & \textbf{1.7021} & 0.1118 & 0.3932 & 0.9080 \\
Qwen2.5-Omni-3B SFT + GRPO (Ours) & A+V & 0.5164 & 0.7740 & 0.4990 & 0.6222 & $-$1.3967 & 1.7259 & 0.1243 & 0.4149 & 0.9136 \\
Qwen2.5-Omni-7B SFT (Ours) & A+V & 0.5157 & 0.7697 & 0.4946 & 0.6090 & $-$1.3627 & 1.7325 & 0.1125 & 0.3973 & 0.9220 \\
Qwen2.5-Omni-7B SFT + GRPO (Ours) & A+V & \textbf{0.5624} & \textbf{0.8021} & \textbf{0.5510} & \textbf{0.6498} & $-$1.3759 & 1.7092 & 0.1293 & 0.4216 & 0.9253 \\
\bottomrule
\end{tabular}%
}
\end{table*}

\subsection{Discussion}

\noindent\textbf{Complementarity of the evaluation metrics.}
The results illustrate why no single metric is enough on its own to assess dense captioning of instructional videos. The cascade baselines obtain the best captioning scores but oversegment the clips in 89\% and 82\% of cases for the 7B and 32B models, respectively. Because captioning metrics are computed on matched steps only, every additional predicted step increases the chance of finding a similar caption. For instance, an alternative metric combining semantic similarity and granularity level such as weighting ROUGE-L by the ratio $\min(n_v,m_v)/\max(n_v,m_v)$ to account for unmatched steps changes the ranking of the approaches, with our trained 7B model ranking first (details in Supplementary Material \ref{suppl:semantic_granularity}). Conversely, mIoU is tolerant to undersegmentation by design, since a degenerate case such as a single step covering the whole clip reaches a perfect $mIoU=1$ (Supplementary Material \ref{suppl:trivial_baselines}). In particular, the video-only TRACE and MedGRPO approaches output a single step in 43\% and 39\% of the clips, respectively, which is only revealed by $\Delta_a$ and $J_\tau$. This notably leads MedGRPO to reach the highest mIoU among the baselines (0.7994), above our SFT 7B model. Finally, it should be noted that the IoU depends on the captioning style through the BERTScore-based matching, which can lead to models outputting captions with a different style as the GT underperforming on this metric (Supplementary Material \ref{suppl:time_matched}).

\noindent\textbf{Granularity shift between training and test annotations.}
The test annotations were generated following a stricter step definition than the training annotations when it comes to granularity while under the same step protocol. They are therefore finer-grained than the training annotations: test clips contain 4.83 steps on average against 3.81 for training clips, for similar clip lengths (62 vs. 66 s). As a result, our fine-tuned models tend to undersegment the test clips as shown by the negative values of $\Delta$ (fewer predicted than GT steps in 58\% of clips). Our models nevertheless remain far ahead of all baselines on temporal metrics despite this distribution gap.

\noindent\textbf{Role of the input modalities.}
In terms of captioning quality, the good performances of the cascade baselines and the relatively low performance of the video-only baselines, including MedGRPO despite its training on medical videos, hint at the importance of speech and its associated transcript for instructional content in medical videos. Based on this observation, we carry out a modality ablation study whose results are reported in Supplementary Material \ref{suppl:modality_ablation}. Our results indicate that video-only fine-tuned models underperform, while fine-tuned audio-only models perform equally or better than models leveraging both modalities. This observation seems to be consistent with previous reports that open-source omni models encounter limitations in their reasoning capabilities when multiple modalities are simultaneously used~\cite{li2025-omnibench}.

\noindent\textbf{Limitations.}
Although every test clip was verified by human annotators, the 800 clips accepted by the LLM judge were only spot-checked, 60 clips (tier D) have no human anchor, and most captions were written by an LLM, although further verified. We also observed that the quality filtering tended to remove very short and very long clips, which may bias the test benchmark towards clips of intermediate length. Training and test annotations follow different step definitions, which can lead to differences in step granularity as discussed above. Finally, our training framework was only evaluated on Qwen2.5-Omni models, so generalisation of our approaches should be tested on different families of models.
\section{Conclusion}
\label{sec:conclusion}
We introduced \textit{MedInstructBench}, a new multimodal benchmark dataset for procedural step segmentation and captioning of medical instructional videos, whose test annotations are anchored on human annotations, refined and captioned by LLMs under LLM-as-a-judge quality control, and verified by human annotators. Since the granularity of instructional steps is inherently ambiguous, we proposed an evaluation framework that jointly assesses temporal grounding, step granularity and captioning quality. Qwen2.5-Omni models trained with SFT followed by GRPO using rewards covering the same three dimensions substantially outperformed various baselines from the state-of-the-art, while captioning metrics favoured transcript-based approaches that strongly over-segment, thus showing the need for granularity-aware evaluation. Future work will include the definition of finer-grained steps on the training dataset, and testing generalisation capabilities of our proposed training framework on different model families. We hope our proposed benchmark provides useful resources for the fine-tuning of open-source omni models for medical-related downstream tasks.
\section*{LLM usage statement}
\label{sec:llm_usage statement}
Claude Opus 5.5 was used for brainstorming, information collection and to assist the writing of the manuscript, including the preparation of the Figures. Claude Opus 5.5, Gemini 3 Flash, Gemini 3 Pro, Gemini 3.1 Pro, GPT-4o, GPT-5.4-mini, Qwen3.5 and Qwen3-Omni were used in the process of creating the training data and benchmark annotations. Claude Code was used to assist with the implementation of the methods described in the paper.

{
    \small
    \bibliographystyle{ieeenat_fullname}
    \bibliography{main}
}

\clearpage
\appendix
\maketitlesupplementary


\section{Code and data availability}
\label{suppl:availability}

The code for data curation, training, inference and evaluation, together with the \textit{MedInstructBench} test annotations and the \textit{MedInstruct10K} training corpus, is available at \url{https://github.com/Frederic-Li-Hanchen/medinstructbench}.
The code is released under the Apache 2.0 licence and the annotations under the CC BY-NC 4.0 licence. The videos themselves are not redistributed: as for MedVidQA and HealthVidQA, the annotations refer to the source YouTube videos by their identifiers and clip boundaries. The fine-tuned models follow the licences of their base models: Apache 2.0 for the 7B models and the Qwen Research License for the 3B model. The licence of the transcripts does not extend to the transcribed speech, which remains the property of the creators of the videos.

\section{Benchmark curation details}
\label{suppl:curation}
\subsection{Human annotation and truth discovery}
\label{suppl:truth_discovery}

\noindent\textbf{Human annotation.}
Three annotators, recruited in our research team and trained on the step protocol of Sec.~\ref{subsec:task}, annotated the 2{,}903 clips from MedVidQA~\cite{medvidqa} following that protocol. Each annotator watched a clip with its audio and marked the onset of every step without captions. All annotators agreed to the release of their annotations. 2{,}011 clips (69\%) received three annotations, 365 two, 325 one and 202 none.

\noindent\textbf{Why truth discovery.}
The annotators largely agree on which steps a clip contains, but not on their number or exact onset: on the clips with three annotations, all three mark the same number of transitions in only 14\% of the clips, and matched transitions of two annotators lie 4.5\,s apart on average. Merging them is therefore not a voting problem. The marks are continuous, their number differs between annotators, it is unknown which marks refer to the same transition, and annotators are not equally reliable, nor is one annotator equally reliable on every clip (\eg with fatigue or growing familiarity over an annotation session). Majority voting, averaging or the median ignore all of this. Truth discovery~\cite{li2016survey} addresses this by estimating the true values jointly with the reliability of each source, so that reliable annotations weigh more without any annotator being trusted blindly. We therefore adapt truth discovery to step transitions and use it to merge the three annotations of a clip into one consensus. The consensus serves as a human anchor, not as ground truth: the fuser may still move, reject or add boundaries (Sec.~\ref{suppl:fusion}), and the result is verified by humans (Sec.~\ref{suppl:human_verification}). For clips with one or two annotations, the boundaries of each annotator are passed to the fuser directly: a single annotation leaves nothing to reconcile, and with two annotations a disagreement cannot be attributed to either annotator, so a consensus would only average two conflicting marks into a time neither annotator chose.

\noindent\textbf{Method.}
Our method is based on a Gaussian mixture model (GMM). For clip $v$, the transitions $y_{jv,i}$ marked by annotator $j$ are drawn from a GMM whose means are the consensus transitions $X^*_{v,k}$, shared by all annotators, and whose precision $\lambda_{jv}$ is the reliability of annotator $j$ on clip $v$:
\begin{equation}
y_{jv,i} \sim \sum_{k=1}^{K_v} \frac{1}{K_v}\, \mathcal{N}\big(X^*_{v,k},\, \lambda_{jv}^{-1}\big), \qquad K_v = \max_j n_{jv}.
\label{eq:td_gmm}
\end{equation}
EM alternates between the correspondence of each mark to the consensus transitions (E-step) and the update of the transitions and reliabilities (M-step):
\begin{gather}
r_{jv,ik} = \frac{\mathcal{N}(y_{jv,i};\, X^*_{v,k}, \lambda_{jv}^{-1})}{\sum_{k'} \mathcal{N}(y_{jv,i};\, X^*_{v,k'}, \lambda_{jv}^{-1})},
\label{eq:td_resp}\\
X^*_{v,k} \leftarrow \frac{\sum_{j} \lambda_{jv} \sum_{i} r_{jv,ik}\, y_{jv,i}}{\sum_{j} \lambda_{jv} \sum_{i} r_{jv,ik}},
\label{eq:td_mean}\\
\lambda_{jv} \leftarrow \min\!\left(\frac{\sum_{v'} G_W(v,v')\, \tilde N_{jv'}}{\sum_{v'} G_W(v,v')\, \tilde S_{jv'}},\, \lambda_{\max}\right),
\label{eq:td_prec}
\end{gather}
where $\tilde N_{jv}=\sum_{k,i} r_{jv,ik}$, $\tilde S_{jv}=\sum_{k,i} r_{jv,ik}\,(y_{jv,i}-X^*_{v,k})^2$, and $G_W$ is a Gaussian kernel over the clips annotated before and after $v$. Eq.~\eqref{eq:td_mean} gives more weight to reliable annotators, and Eq.~\eqref{eq:td_prec} lets reliability drift smoothly over the annotation session while pooling enough marks to estimate it. $K_v$ is deliberately overestimated: after convergence, consensus transitions with little total responsibility $\sum_{j,i} r_{jv,ik}$ are pruned and close ones are merged. Details are given in the released code.

\subsection{Automatic boundary signals}
\label{suppl:boundary_signals}

\noindent\textbf{Why additional automatic signals.}
Human boundaries are precise but can miss steps, and under our protocol a step may start in any modality (Sec.~\ref{subsec:task}). We therefore add three complementary signals, following the ways a step can start: the narration announces it, the visual content changes, or the action takes an unexpected course. Each signal is run on all 2{,}903 clips.

\noindent\textbf{Signals.}
\textit{Transcript.} WhisperX~\cite{bain2023-whisperx} (Whisper large-v3) transcribes the full video with word timestamps. Qwen3.5-27B, in thinking (reasoning) mode, reads the transcript of the clip with 20\,s of context on each side and segments it into steps under the step protocol adapted to speech, \ie it judges from what is said and when, since it sees no frames.
\textit{Visual change.} DINOv3~\cite{simeoni2025-dinov3} (ViT-L) embeds frames at 2\,fps, and kernel change-point detection on the feature sequence places the boundaries.
\textit{Latent prediction error.} Following event segmentation theory~\cite{zacks2007-eventperception, wang2023coseg}, an event boundary is perceived when the prediction of what happens next fails. We use the latent prediction error of V-JEPA~2~\cite{assran2025-vjepa2} (ViT-g): its predictor predicts the latent features of upcoming frames from the past ones in a window sliding by 1\,s, and boundaries are placed where the prediction error rises most steeply.
Boundaries of different signals within 2\,s are merged into one candidate, which records the signals that support it. Detailed settings are given in the released code.

\noindent\textbf{Why filtering.}
The signals over-propose: a clip receives 12.7 candidates on average, against 3.3 transitions marked by an annotator, and 54\% of the candidates are supported by a single signal (Table~\ref{tab:signals}). The visual signals in particular fire on any visual change, \eg camera cuts or hand movements within a step. Passing all of them to the fuser would bury the human boundaries under spurious ones. We therefore admit automatic candidates in inverse proportion to the human evidence. For clips with three annotations, Qwen3-Omni-30B-A3B-Thinking~\cite{xu2025-qwen3omni} watches the clip with its full audio (up to 2\,fps) and, under the step protocol, keeps (possibly moving it by up to 1\,s) or rejects each candidate; it cannot add boundaries, and candidates are shown as times only, without their signals. Prompts and detailed settings are in the released code.

\noindent\textbf{Statistics.}
The signals are complementary: 26--40\% of the candidates of each signal are proposed by it alone, and only 9\% of the candidates are supported by all three. About half of the transcript candidates are also proposed by each visual signal (52\% by DINOv3, 51\% by V-JEPA~2), and 53\% of the DINOv3 candidates by V-JEPA~2; this agreement is partly by chance, since the visual candidates are dense. Qwen3-Omni keeps 34\% of the candidates (4.3 per clip), more often when more signals support them (32\%, 36\% and 40\% for one, two and three signals), and half of the kept candidates come from a single signal.

\begin{table}[t]
\centering
\caption{Boundary candidates per signal on the 2{,}903 clips: number per clip, share proposed by this signal only, and share kept by Qwen3-Omni. A candidate counts for every signal that supports it.}
\label{tab:signals}
\footnotesize
\setlength{\tabcolsep}{4pt}
\begin{tabular}{l r r r}
\toprule
Signal & Per clip & Single & Kept \\
\midrule
Transcript (Qwen3.5) & 3.97 & 25.7\% & 38.1\% \\
Visual change (DINOv3) & 7.49 & 34.2\% & 36.0\% \\
Pred.\ error (V-JEPA~2) & 8.16 & 40.2\% & 32.5\% \\
\midrule
All & 12.68 & 54.2\% & 33.9\% \\
\bottomrule
\end{tabular}
\end{table}

\subsection{Tier-aware fusion and captioning}
\label{suppl:fusion}

We fuse the boundaries in a tier-aware manner: the automatic candidates given to the fuser depend on the tier of the clip (Sec.~\ref{subsec:curation}). Human boundaries are precise but can miss steps, while automatic candidates recover missed steps at the cost of many spurious ones (Sec.~\ref{suppl:boundary_signals}). The fewer human annotations a clip has, the more steps are likely to be missed, so we admit automatic candidates in inverse proportion to the human evidence: only the candidates confirmed by Qwen3-Omni next to the consensus of tier-A clips, but all candidates for tier-D clips. In every tier, the fuser is told neither the tier nor where a candidate comes from, so that it judges each candidate on the clip rather than on its origin.

\noindent The fuser, Claude Opus~5.5 (adaptive thinking, high effort), receives the question, the clip as frames at 1\,fps labelled with their time, the word-timestamped transcript cut to the clip, and the candidate times, merged within 2\,s (Fig.~\ref{fig:fusion_prompt}). Under the step protocol, it keeps each candidate, possibly moving it by up to 2\,s to the onset of the step, or rejects it, inserts boundaries that no candidate proposed, and writes one imperative caption per step. For every boundary it returns the candidates it uses, the onset modality and the evidence (quoted speech or what is seen), and for every rejected candidate a reason, so that each decision can be audited.

\noindent Over the 2{,}903 clips, the fuser receives 19{,}363 candidates (6.67 per clip) and keeps 8{,}254 of them (43\%) as final boundaries; the others are rejected (Table~\ref{tab:fusion}). In every tier it keeps candidates proposed by both humans and automatic signals most often, and in tier A it keeps human candidates about twice as often as automatic ones (56\% \vs 29\%). Rejected candidates mostly belong to the same step as a kept one (42\%) or carry no instruction (38\%). 23\% of the boundaries are inserted, two thirds of them at a spoken instruction. The fusion yields 3.66 boundaries per clip and captions of 13.3 words on average.

\begin{table}[t]
\centering
\caption{Fusion per tier (Sec.~\ref{subsec:curation}). Cand.: candidates given to the fuser per clip. Kept: share of these candidates that the fuser keeps as a boundary, by who proposed them: humans only (H), humans and automatic signals (H+A), or automatic signals only (A); tier-D clips have no human candidates. Ins.: share of the final boundaries that the fuser inserted without a candidate. Bound.: final boundaries per clip.}
\label{tab:fusion}
\footnotesize
\setlength{\tabcolsep}{3.5pt}
\begin{tabular}{l r r r r r r r}
\toprule
 & & & \multicolumn{3}{c}{Kept} & & \\
\cmidrule(lr){4-6}
Tier & Clips & Cand. & H & H+A & A & Ins. & Bound. \\
\midrule
A & 2{,}011 & 7.25 & 56\% & 65\% & 29\% & 26\% & 4.31 \\
B & 365 & 5.00 & 28\% & 56\% & 27\% & 9\% & 2.05 \\
C & 325 & 6.93 & 32\% & 67\% & 34\% & 8\% & 3.22 \\
D & 202 & 3.45 & -- & -- & 22\% & 9\% & 0.81 \\
\midrule
All & 2{,}903 & 6.67 & 53\% & 64\% & 29\% & 23\% & 3.66 \\
\bottomrule
\end{tabular}
\end{table}

\begin{figure}[t]
\centering
\begin{promptbox}{Fusion and captioning prompt (abridged)}
\psub{System message}
You are producing the ground-truth steps for a benchmark of medical instructional videos: the step boundaries and a caption for every step. \pskip{} You receive the segment as frames sampled at 1 frame per second, each labelled with its time in the full video, together with a time-stamped transcript of the speech in the segment. \pskip{} Treat the frames and the transcript together as the video. You also receive candidate boundary times. Decide the final step boundaries of the segment under the step definition below, using what the video shows and says as the final authority, then caption each step.

\textbf{The step definition:} \pskip{} (the step protocol, Fig.~\ref{fig:teaser}b)

\textbf{The candidates:} Which source proposed a candidate is deliberately not shown: judge each one only by what the video shows and says at that time. The candidates are hypotheses: accept or reject each one under the definition above. \pskip{} Place the boundary at the first appearance of the next step, up to 2 seconds from the candidate's time, and cite the candidate.

\textbf{What to return:} every interior boundary, in time order, with \texttt{t}, \texttt{candidate\_ids}, \texttt{origin} (candidate / inserted), \texttt{insert\_reason}, \texttt{onset\_modality} (spoken / on-screen text / performed), \texttt{step\_caption} and \texttt{evidence} (what is heard, quoting the words, or seen). Insert a boundary wherever the definition requires one and no candidate is near it. Then list each candidate you did not use, with a reason: same step, not an instruction, repetition, duplicate, onset elsewhere, no transition, other.

\textbf{Captions:}
\begin{plist}
  \item[--] Ensure the caption matches the action shown \emph{exactly} in that time range; if the instruction is only spoken or shown as on-screen text, caption that instruction.
  \item[--] Use clear, concise, \textbf{imperative natural language} with correct health/medical terminology where applicable.
  \item[--] Caption the instruction itself in one succinct imperative sentence. Explanations, reasons or contextual information may be left out.
\end{plist}
\psub{User message}
\textbf{Question the video answers:} ``\pslot{question}'' \quad \textbf{Answer segment:} \pslot{start} to \pslot{end}. \pskip{}\\
\textbf{Candidate boundaries:} \pslot{candidates} \quad \textbf{Transcript:} \pslot{transcript}\\
Decide the step boundaries of this segment under the step definition, caption every step, and account for every candidate.
\end{promptbox}
\caption{Prompt of the Claude Opus~5.5 fuser (abridged; \pskip{} marks omitted text, and the full prompt is in the released code). The frames precede the user message, and candidates are given as an id with a time or a short time window, without their source.}
\label{fig:fusion_prompt}
\end{figure}

\subsection{LLM judge and human verification}
\label{suppl:human_verification}

Gemini~3.1~Pro (high thinking level), which is neither a boundary source nor a captioner, judges every fused clip (Table~\ref{tab:verification}, Fig.~\ref{fig:judge_prompt_b}). It watches the answer segment at 1\,fps with its audio and reads the question and the steps, without knowing their source. After a demonstration check, it lists problems under the five rubrics of Sec.~\ref{subsec:curation}, each with the rule it breaks, a severity (small or serious), evidence and a fix. Code turns the problems into ratings (2: none; 1: one or two small; 0: otherwise) and a verdict: \emph{accept} if all are 2, \emph{reject} if nothing is demonstrated, and \emph{revision} otherwise. Two identical runs on 50 clips give the same verdict for 45 of them.

\noindent Revision clips with a serious problem are re-fused by Opus~5.5, which receives its first-run steps and the judge's problems in place of the candidates (Fig.~\ref{fig:fusion_prompt}), and are then judged afresh; Opus follows 58\% of the problems. Rejected clips are judged twice and discarded if still not demonstrated.

\begin{figure}[t]
\centering
\includegraphics[width=\linewidth]{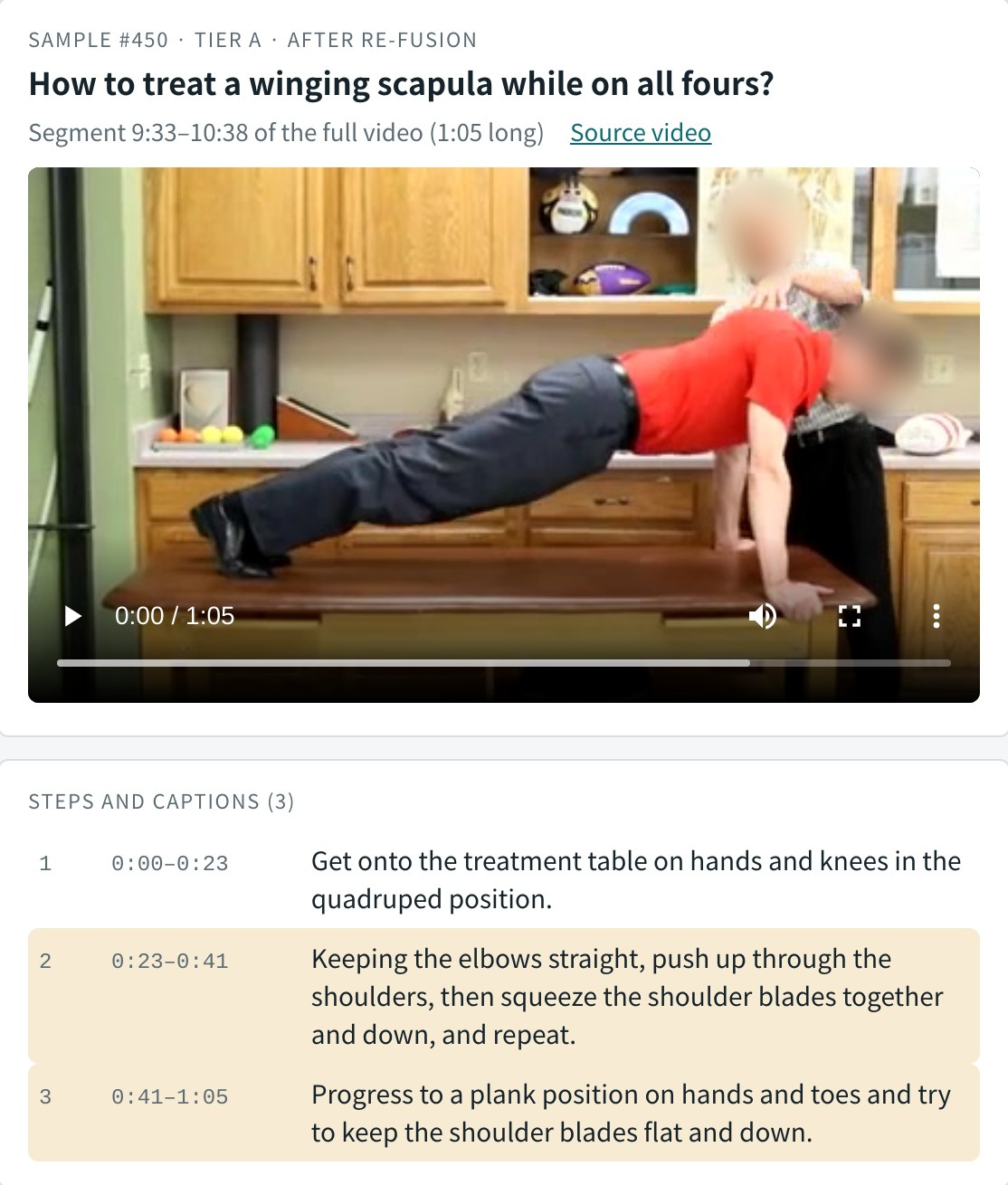}\\[1pt]
{\footnotesize (a)}\\[3pt]
\includegraphics[width=\linewidth]{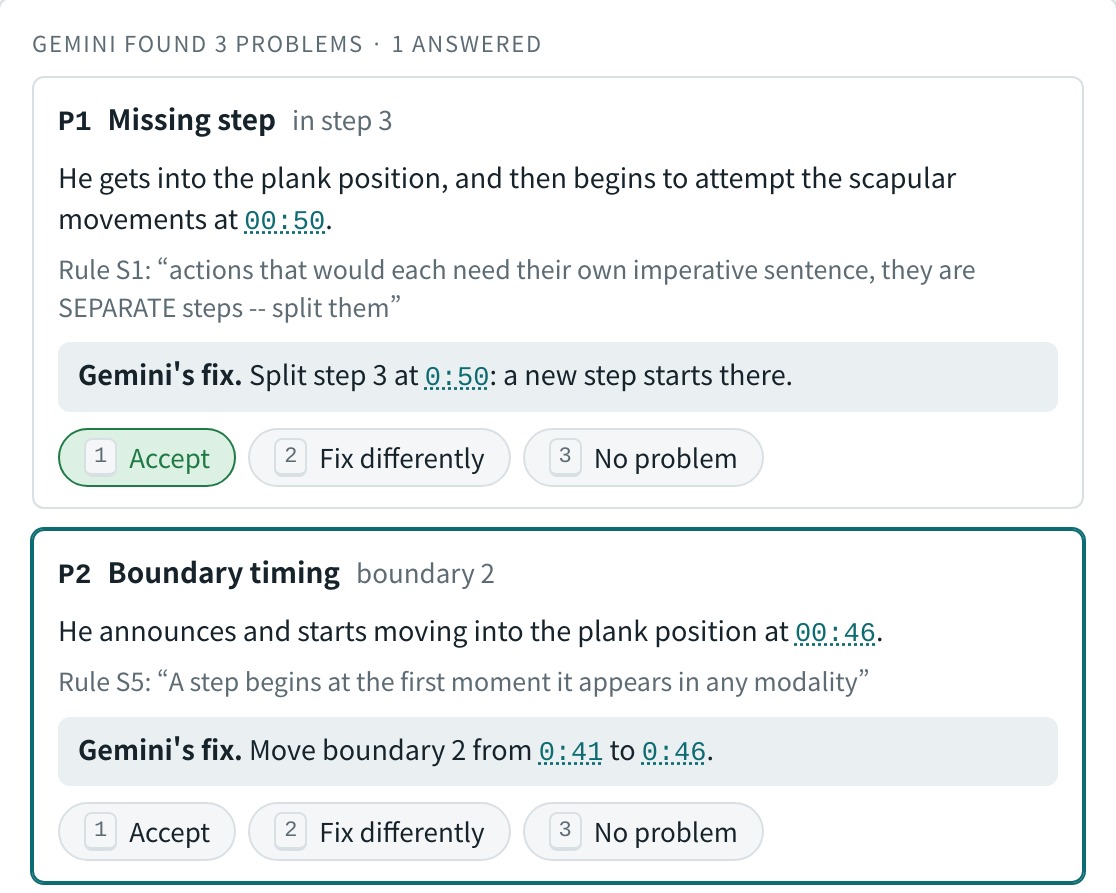}\\[1pt]
{\footnotesize (b)}
\caption{Human verification page for a clip marked for revision. (a) The question, the segment with audio, and the fused steps. (b) The problems flagged by the judge, each with its evidence, the rule it breaks and a fix; the annotator accepts the fix, gives another fix, or marks no problem (here, problem 1 is accepted). The page also shows the transcript and the steps that result from the answers.}
\label{fig:review_page}
\end{figure}

\noindent Two additional annotators, disjoint from those of Sec.~\ref{suppl:truth_discovery}, verify the clips on the same rubrics independently (Fig.~\ref{fig:review_page}). For every problem flagged by the judge, they accept its fix, give another fix, or mark it as no problem. Their answers are then cross-checked: the clips where they differ or carry a note (246) are discussed by both annotators, and the clips on which they cannot reach an agreement are discarded. Both annotators confirm the 7 rejects, and 50 random accepted clips are spot-checked and all kept. Re-timed steps without an agreed revised caption by two annotators (1{,}450) are recaptioned by Opus and checked by a caption-only Gemini judge.

\begin{table}[t]
\centering
\caption{LLM judge and human verification: clips after each stage. Verdicts are given as accept / revision / reject.}
\label{tab:verification}
\resizebox{\linewidth}{!}{%
\begin{tabular}{l l r}
\toprule
Stage & Model & Clips \\
\midrule
Fusion, single-step clips dropped (Sec.~\ref{suppl:fusion}) & Opus 5.5 & 2{,}689 \\
\midrule
(1) Judge & Gemini 3.1 Pro & 493 / 2{,}130 / 66 \\
(2) Rejects judged again, no demonstration discarded & Gemini 3.1 Pro & 2{,}634 \\
(3) Re-fusion of clips with a serious problem, single-step dropped & Opus 5.5 & 1{,}381 of 1{,}455 \\
(4) Fresh judgment of re-fused clips & Gemini 3.1 Pro & 304 / 1{,}070 / 7 \\
After the LLM judge & & 800 / 1{,}753 / 7 \\
\midrule
(5) Human check of rejected clips & -- & 0 of 7 kept \\
(6) Human spot check of accepted clips (50) & -- & 800 of 800 kept \\
(7) Human revision, small problems only & -- & 970 of 999 kept \\
(8) Human revision, serious problems (one problem: 206) & -- & 204 of 754 kept \\
(9) Captions of re-timed steps & Opus 5.5 + Gemini 3.1 Pro & 1{,}450 steps \\
\midrule
\textit{MedInstructBench} & & 800 + 970 + 204 = 1{,}974 \\
\bottomrule
\end{tabular}%
}
\end{table}

\begin{figure}[t]
\centering
\begin{promptbox}{Judge prompt (abridged)}
\psub{System message}
You are reviewing step annotations for a benchmark of medical instructional videos. Each sample consists of a question, the segment of a video selected as its answer, and a proposed division of that segment into consecutive steps, each with a one-sentence caption. \pskip{} Human reviewers will later apply the same rubrics to the same samples. You receive the segment as a video with its audio, cut exactly at the segment start and end. \pskip{} Both kinds of mistake are costly: passing a sample with a real error lets it into the benchmark, and flagging a sound sample spends a human annotator's time on it for nothing.

\textbf{The step rules} S1--S7 \textbf{and caption rules} C1--C3: \pskip{} (the step protocol, Fig.~\ref{fig:teaser}b, and the caption rules of Fig.~\ref{fig:fusion_prompt})

\textbf{Demonstration check:} Is the procedure demonstrated anywhere in the segment? \texttt{yes} / \texttt{no} / \texttt{unsure}.

\textbf{Rubrics} (question; \textit{small}; \textit{serious} problem):
\begin{plist}
  \item \textbf{Step Completeness:} Does every distinct instruction have its own step? \textit{Closely related actions of one task share a step}; \textit{a distinct exercise, task, body side or item has no step of its own.}
  \item \textbf{Step Validity:} Is every step a real instruction, not a tip, parameter or repetition split off? \textit{A tip, warning, condition, parameter \pskip{} is split off}; \textit{a run of identical repetitions is divided, or a step gives no instruction.}
  \item \textbf{Boundary Timing:} Does each step start when it first appears, within about 2 seconds? \textit{A boundary is more than about 2\,s off}; \textit{an instruction falls in a neighbouring step.}
  \item \textbf{Caption Accuracy:} Is what each caption states right for its own time range? \textit{A stated detail is imprecise}; \textit{a wrong action, side, body part or number, or something not shown or said.}
  \item \textbf{Caption Form:} Is each caption one clear, imperative sentence with correct terms? \textit{Wordy, awkward or not imperative}; \textit{no instruction, or a misleading medical term.}
\end{plist}

\textbf{How to judge:} Judge only against the rules above. \pskip{} Each problem has \texttt{rule}, \texttt{rule\_quote} (copied exactly, at least 3 words; if you cannot quote a rule for it, it is not a problem), \texttt{location\_id}, \texttt{severity}, \texttt{evidence} (what is heard, quoting the words, or seen, and when) and \texttt{suggested\_fix}.
\psub{User message}
\textbf{Question the video answers:} ``\pslot{question}'' \quad \textbf{Answer segment:} the video above, 00:00 to \pslot{end}.\\
\textbf{Proposed steps:} \pslot{steps} \quad \textbf{Interior boundaries:} \pslot{boundaries}\\
Judge this sample: first the demonstration check; unless it skips them, then the 5 rubrics one by one, in order, each with its problems.
\end{promptbox}
\caption{Prompt of the Gemini~3.1~Pro judge (abridged; \pskip{} marks omitted text, and the full prompt is in the released code). The video precedes the user message. The judge only lists problems; the ratings and the decision are computed from them in code.}
\label{fig:judge_prompt_b}
\end{figure}

\subsection{Benchmark statistics}
\label{suppl:statistics}

\textit{MedInstructBench} contains 1{,}974 question--clip pairs from 737 videos, with 34\,h of video and 9{,}542 steps (Table~\ref{tab:bench_stats}). Its steps are finer than those of \textit{MedInstruct10K} (Table~\ref{tab:train_stats}): 4.83 \vs 3.81 steps per clip, lasting 12.9 \vs 17.3\,s on average, since the test protocol separates every instruction and keeps spoken-only steps (Sec.~\ref{subsec:task}).

\noindent \textbf{Onset modality.} For every step boundary, the fuser records where the next step first appears (Sec.~\ref{suppl:fusion}). Of the 6{,}936 final boundaries that keep this label (92\%; the others were added or moved by the human verification described in Sec.~\ref{suppl:human_verification}), 78.7\% start in speech, 19.2\% in the performed action and 2.1\% in on-screen text, and 628 clips (32\%) mix at least two onset modalities at the same time. Steps are thus mostly announced before they are shown, so their onsets cannot be found from the visual frames alone.

\begin{figure}[t]
\centering
\includegraphics[width=\linewidth]{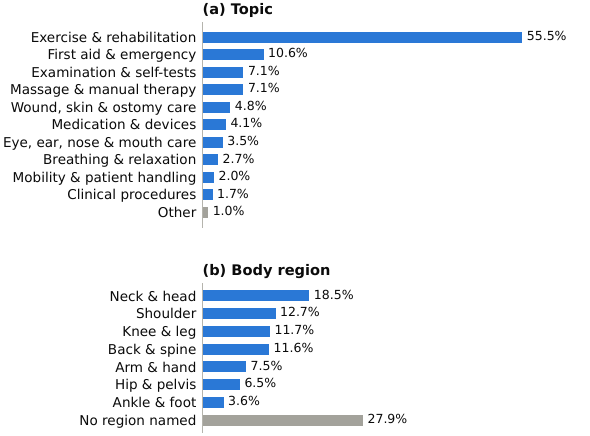}
\caption{Distribution of the 1{,}974 clips (a) by topic and (b) by the body region named in the question.}
\label{fig:topics}
\end{figure}

\noindent \textbf{Topics and keywords.} Fig.~\ref{fig:topics} groups the clips by topic and body region, assigned by keyword rules. Exercise and rehabilitation dominates (56\%), followed by first aid (11\%), examination and self-tests, and massage (7\% each); the neck, shoulder, knee and back are the most frequent regions. Table~\ref{tab:keywords} lists the most frequent words. Questions mostly ask how to relieve pain through exercise or stretching, and captions begin with posture and movement verbs (\emph{place}, \emph{lie}, \emph{pull}, \emph{sit}, \emph{hold}) and name body parts and equipment (towel, wall, chair, band); 13\% of the captions keep a parameter (a number of seconds, minutes, times or repetitions).

\noindent \textbf{Comparison.} Table~\ref{tab:compare} compares \textit{MedInstructBench} with video datasets that annotate temporal segments. Most segment whole videos from vision alone, into overlapping events or into steps separated by gaps. MedVidBench converts existing labels into instructions. LongVALE and OmniDCBench also caption audio and speech, but divide general videos into events with gaps or scenes rather than instructions. MedVidQA and M$^3$-Med condition on a health question but localise a single, uncaptioned answer segment. Ours is the only one that divides the answer to a health question into steps under an explicit protocol (dense procedural captioning on medical instructional videos): the steps are consecutive, one per distinct instruction, and each starts where it first appears in vision, audio or speech, since a step is often announced before it is shown.

\begin{table}[t]
\centering
\caption{Statistics of \textit{MedInstructBench}: mean (median) [range]. Onset modalities are shares of the 6{,}936 boundaries that keep the label of the fuser.}
\label{tab:bench_stats}
\footnotesize
\begin{tabular}{l r}
\toprule
Question--clip pairs & 1{,}974 \\
Videos & 737 \\
Distinct questions & 1{,}958 \\
Total clip duration & 34.1\,h \\
Steps & 9{,}542 \\
Steps per clip & 4.83 (4) [2--38] \\
Clip duration (s) & 62.1 (53) [4--298] \\
Step duration (s) & 12.9 (8) [1--135] \\
Caption length (words) & 13.2 (13) [1--36] \\
Caption vocabulary (words) & 4{,}190 \\
Question length (words) & 10.9 (11) [4--23] \\
Clips with 3 / 2 / 1 / 0 human annotations & 1{,}494 / 237 / 183 / 60 \\
Onset: spoken / performed / on-screen text & 78.7 / 19.2 / 2.1\% \\
Clips mixing onset modalities & 628 (32\%) \\
\bottomrule
\end{tabular}
\end{table}

\begin{table*}[t]
\centering
\caption{Most frequent words in the questions and captions of \textit{MedInstructBench}, each with a real example (keyword in red).}
\label{tab:keywords}
\footnotesize
\begin{tabular*}{\textwidth}{@{\extracolsep{\fill}} l r l}
\toprule
Word & Share & Example \\
\midrule
\multicolumn{3}{l}{\textbf{Question words} (share of the 1{,}974 questions containing the word)} \\
\quad pain & 23.3\% & How to treat long-lasting foot \textcolor{red}{pain} by stretching the heel? \\
\quad exercise & 17.2\% & How can I do warm-up \textcolor{red}{exercises} for my wrist? \\
\quad treat & 12.4\% & How to \textcolor{red}{treat} and further prevent blisters in the foot? \\
\quad stretch & 11.6\% & How can i \textcolor{red}{stretch} my upper back to relieve shoulder pain? \\
\quad neck & 10.9\% & How to strengthen the \textcolor{red}{neck} with isometric exercises? \\
\quad shoulder & 10.5\% & How to exercise with a chair to treat \textcolor{red}{shoulder} bursitis? \\
\quad muscle & 10.0\% & How to warm up the neck \textcolor{red}{muscles}? \\
\quad relief & 8.0\% & How to do heel toe raises for knee pain \textcolor{red}{relief}? \\
\quad relieve & 5.8\% & How to \textcolor{red}{relieve} tension in the neck and shoulders with the fan pose? \\
\quad leg & 5.1\% & How to regain the balance sense on \textcolor{red}{leg} after surgery? \\
\midrule
\multicolumn{3}{l}{\textbf{Caption verbs} (share of the 9{,}542 captions beginning with the verb)} \\
\quad place & 7.9\% & \textcolor{red}{Place} a mini resistance band around both knees. \\
\quad lie & 3.0\% & \textcolor{red}{Lie} flat on your back with knees bent. \\
\quad perform & 2.8\% & \textcolor{red}{Perform} 30 chest compressions on the center of the chest. \\
\quad pull & 2.7\% & \textcolor{red}{Pull} the toes up toward the knee. \\
\quad sit & 2.5\% & \textcolor{red}{Sit} on the tennis ball and roll your glutes over it. \\
\quad hold & 2.3\% & \textcolor{red}{Hold} your breath for up to 10 seconds. \\
\quad press & 1.8\% & \textcolor{red}{Press} on the tragus again to push the drop in. \\
\quad stand & 1.7\% & \textcolor{red}{Stand} beside a chair and hold its back for balance. \\
\quad repeat & 1.6\% & \textcolor{red}{Repeat} the knee extension with the left leg, alternating sides. \\
\quad raise & 1.6\% & \textcolor{red}{Raise} the bottom leg with the knee extended, then lower it back down. \\
\midrule
\multicolumn{3}{l}{\textbf{Caption nouns} (share of the 9{,}542 captions containing the noun)} \\
\quad hand & 12.1\% & Rest the forearm and relaxed \textcolor{red}{hand} over the edge of the seat. \\
\quad arm & 9.7\% & Raise the \textcolor{red}{arms} overhead to assess the next shoulder motion. \\
\quad knee & 9.0\% & Widen your \textcolor{red}{knees} apart on the mat. \\
\quad leg & 8.8\% & Relax the hanging \textcolor{red}{leg} so its weight provides traction to the hip. \\
\quad head & 8.2\% & Return your \textcolor{red}{head} to the middle position. \\
\quad shoulder & 7.4\% & Sit upright and squeeze your \textcolor{red}{shoulder} blades together. \\
\quad foot & 5.4\% & Wrap the bath towel around your \textcolor{red}{foot}. \\
\quad elbow & 4.3\% & Press the \textcolor{red}{elbow} into the knee to stretch the upper back. \\
\quad hip & 4.1\% & Extend the knee passively with the \textcolor{red}{hip} held at 90 degrees. \\
\quad towel & 3.9\% & Wrap the \textcolor{red}{towel} underneath the knee to hold the ice pack in place. \\
\bottomrule
\end{tabular*}
\end{table*}

\begin{table*}[t]
\centering
\caption{Comparison with video datasets that annotate temporal segments. Samples: annotated units, \ie a video, an instruction with its video (MedVidBench), a question with its video (MedVidQA, M$^3$-Med) or a question with its clip (ours). Len.: mean duration of the input video or clip of a sample. Seg.: segments per sample. Captions / Timestamps: modalities that the captions describe / that the segment boundaries consider among vision (V, including on-screen text), audio (A) and speech (S). Protocol: an explicit definition of what forms a step (Sec.~\ref{subsec:task}); ours requires consecutive steps, which cover the clip without gaps or overlaps, one per distinct instruction, each starting where it first appears in speech, the performed action or on-screen text. Q: segments conditioned on a question. Annot.: human (H), generated (G), or generated and human annotations/verifications combined (H+G). --: not applicable or not reported.}
\label{tab:compare}
\footnotesize
\begin{tabular*}{\textwidth}{@{\extracolsep{\fill}} l r r r c c c c c}
\toprule
Dataset & Samples & Len.\,(s) & Seg. & Captions & Timestamps & Protocol & Q & Annot. \\
\midrule
ActivityNet Captions~\cite{krishna2017-activitynetcaptions} & 20k & 180 & 3.7 & V & V & $\times$ & $\times$ & H \\
YouCook2~\cite{zhou2018-youcook2} & 2{,}000 & 316 & 7.7 & V & V & $\times$ & $\times$ & H \\
COIN~\cite{tang2019-coin} & 11{,}827 & 142 & 3.9 & V & V & $\times$ & $\times$ & H \\
HT-Step~\cite{afouras2023-htstep} & 19.7k & 384 & 5.9 & V & V & $\times$ & $\times$ & H \\
NurViD~\cite{hu2023-nurvid} & 1{,}538 & 338 & -- & V & V & $\times$ & $\times$ & H \\
MedVidBench~\cite{su2026-medgrpo} & 532k & -- & -- & VS & V & $\times$ & $\checkmark$ & H+G \\
\midrule
LongVALE~\cite{geng2025longvale} & 8{,}411 & 235 & 12.6 & VAS & VAS & $\times$ & $\times$ & H+G \\
OmniDCBench~\cite{yao2026-timechat} & 1{,}122 & -- & -- & VAS & V & $\times$ & $\times$ & H \\
\midrule
MedVidQA~\cite{medvidqa} & 3{,}010 & 383 & 1 & -- & VS & -- & $\checkmark$ & H \\
M$^3$-Med~\cite{liu2025m} & 12{,}747 & -- & 1 & -- & VS & -- & $\checkmark$ & H \\
\midrule
\textit{MedInstruct10K} (ours, train) & 10{,}441 & 65.9 & 3.8 & VAS & VAS & $\checkmark$ & $\checkmark$ & H+G \\
\textit{MedInstructBench} (ours, test) & 1{,}974 & 62.1 & 4.8 & VAS & VAS & $\checkmark$ & $\checkmark$ & H+G \\
\bottomrule
\end{tabular*}
\end{table*}

\section{MedInstruct10K training corpus}
\label{suppl:training_data}

\textit{MedInstruct10K} is built automatically from the question--clip pairs of HealthVidQA~\cite{healthvidqa} with human check on flagged samples (Table~\ref{tab:train_pipeline}). Gemini 3 Flash first keeps the clips in which a demonstrator performs a hands-on health procedure, and rewrites questions that do not match the clip. Gemini 3.1 Pro then generates the step timeline from the trimmed clip (video and audio) with the prompt of Fig.~\ref{fig:train_prompt}. A GPT-4o judge, given frames at 1\,fps and a timestamped transcript, scores the timeline and the captions (Fig.~\ref{fig:judge_prompt}); rejected pairs are regenerated once by Gemini 3.1 Pro with the judge's feedback and discarded if they fail again, and uncertain pairs are checked manually. As the corpus was built over an extended time period, other versions of the generation and judge models (Gemini 3 Pro, GPT-5.4-mini) were also used at some stages. The main models are listed in Table~\ref{tab:train_pipeline}.

\noindent Three filters matter for the training corpus. (i)~The 115 pairs whose video appears in MedVidQA are removed first, so no training video is a test video for our \textit{MedInstructBench}. (ii)~Clips without a hands-on demonstration (talking heads, animations, slideshows, product reviews) are rejected by the first gate judged by Gemini 3 Flash. (iii)~Pairs with a step longer than 90\,s are removed. The generation prompt for training corpus predates the test protocol of Sec.~\ref{subsec:task}: a step may group several simple actions, and narration-only segments are merged into a step with visible action, so training steps are coarser than test steps (Table~\ref{tab:train_stats}).

\begin{table}[h]
\centering
\caption{Construction of \textit{MedInstruct10K}: question--clip pairs kept after each stage.}
\label{tab:train_pipeline}
\resizebox{\linewidth}{!}{%
\begin{tabular}{l l r}
\toprule
Stage & Model & Pairs \\
\midrule
HealthVidQA~\cite{healthvidqa} & -- & 73{,}223 \\
\quad remove pairs from MedVidQA videos & -- & 73{,}108 \\
\quad remove clips $<5$\,s or $>600$\,s & -- & 72{,}694 \\
\quad download and trim (available videos) & -- & 60{,}591 \\
\midrule
(1) Health-instructional gate & Gemini 3 Flash & 13{,}472 \\
(2) Step generation, round 1 & Gemini 3.1 Pro & 13{,}470 \\
(3) Judge, round 1: accept / regenerate / human & GPT-4o & 7{,}182 / 6{,}069 / 219 \\
(4) Regeneration, round 2 & Gemini 3.1 Pro & 6{,}069 \\
(5) Judge, round 2: accept / discard / human & GPT-4o & 3{,}497 / 2{,}524 / 46 \\
(6) Human check of flagged pairs & -- & 10 of 265 kept \\
(7) Remove pairs with a step longer than 90\,s & -- & 10{,}441 \\
\midrule
\textit{MedInstruct10K} (round 1 + round 2) & & 7{,}018 + 3{,}423 = 10{,}441 \\
\bottomrule
\end{tabular}%
}
\end{table}

\begin{table}[h]
\centering
\caption{Statistics of \textit{MedInstruct10K}: mean (median) [range].}
\label{tab:train_stats}
\footnotesize
\begin{tabular}{l r}
\toprule
Question--clip pairs & 10{,}441 \\
Videos & 3{,}548 \\
Distinct questions (rewritten by the gate) & 8{,}604 (4{,}317) \\
Steps & 39{,}796 \\
Steps per clip & 3.81 (3) [1--26] \\
Clips with a single step & 506 \\
Clip duration (s) & 65.9 (50) [5--531] \\
Step duration (s) & 17.3 (13) [1--90] \\
Caption length (words) & 10.7 (10) [1--59] \\
\bottomrule
\end{tabular}
\end{table}

\begin{figure}[t]
\centering
\begin{promptbox}{Step generation prompt (abridged)}
\psub{System message}
You are an expert Health \& Medical Video Data Creator. Your task is to generate the ``Ground Truth'' step segmentation (timelines and captions) for health-related instructional videos. You analyze the video BOTH visually AND acoustically. \pskip{} You must output ONLY valid JSON:\\[1pt]
\texttt{\{"steps\_list": [\{"step\_caption": "string", "step\_caption\_start": "MM:SS", "step\_caption\_end": "MM:SS"\}]\}}
\psub{User message}
Your goal is to generate a comprehensive, step-by-step guide to answer the question: \textbf{``\pslot{question}''}. \pskip{} \textbf{Video Clip:} A pre-trimmed clip that runs from 00:00 to \pslot{end}. \pskip{} The video clip is the \textbf{Absolute Source of Truth} for content and timing.

\textbf{Execution Workflow:} Watch the entire video clip and identify where step transitions occur. Caption each step in clear, concise, \textbf{imperative natural language} with correct health/medical terminology.

\textbf{Definition of a ``Well-Formed Step'':}
\begin{plist}
  \item \textbf{Complete Action:} a complete, meaningful action event answering part of the question.
  \item \textbf{Granularity:} may consist of multiple simple actions, but should not be split into two complex, distinct instructions.
  \item \textbf{Describability:} described by a \textbf{single, clear, imperative sentence}.
  \item \textbf{Multimodal Timing:} if audio and visual changes are not synchronized, the start time follows the \textbf{first} feature to change.
  \item \textbf{Strict Continuity:} no gaps, no overlaps; the first step starts at 00:00 and the last ends at \pslot{end}.
  \item \textbf{Visual Necessity:} a step MUST contain visual action; narrative-only segments are merged into an adjacent step with visual action.
\end{plist}
\end{promptbox}
\caption{Prompt used to generate the \textit{MedInstruct10K} (abridged; \pskip{} marks omitted text, and the full prompt is in the released code). \pslot{question} and \pslot{end} (the clip duration) are filled for each clip.}
\label{fig:train_prompt}
\end{figure}

\begin{figure}[t]
\centering
\begin{promptbox}{Judge prompt (abridged)}
\psub{System message}
You are an elite Senior Health \& Medical Video Analyst and Quality Assurance Reviewer. Your task: evaluate an AI-generated ``Step Timeline and Caption'' JSON against a health-related instructional video clip and decide whether it qualifies as Ground Truth for training a step-segmentation model. You receive extracted frames (each preceded by its [MM:SS] timestamp) and a timestamped audio transcript. Treat these combined inputs as the continuous video clip itself. \pskip{}

\textbf{Pre-flight gates:}
\begin{plist}
  \item[A.] \textbf{Health-related instructional?} A demonstrator performs a hands-on health/medical/therapeutic/wellness procedure. Talking-head lectures, animated explainers, slideshows, product reviews, \pskip{} do NOT qualify. Fails $\to$ human review.
  \item[B.] \textbf{Question matches the video?} Fails $\to$ still score the steps, and add the feedback ``Question topic does not align with video content''.
\end{plist}

\textbf{Rubric:} the ``Well-Formed Step'' definition of the generation prompt (Fig.~\ref{fig:train_prompt}).

\textbf{Stage 1 --- Timeline alignment (1--5):} Do step boundaries match observable visual or auditory transitions? Is strict continuity satisfied? Apply a \textbf{$\pm$2 second tolerance}. \textbf{Narration-led boundaries are valid}: flag a boundary only when it matches NEITHER the audio NOR the visual transition. \pskip{}

\textbf{Stage 2 --- Caption \& domain accuracy (1--5):} Do the steps comprehensively answer the question? Are captions imperative, concise and clear? Are instruments, anatomy, exercises and actions correctly named? \pskip{}

\textbf{Regeneration feedback:} 1--4 \textbf{categorical} bullets ($\leq$15 words), \eg ``Step granularity too coarse: distinct actions bundled together''; never prescriptive corrections. \pskip{}
\psub{Decision rules}
\begin{plist}
  \item[--] Both gates pass, both scores $\geq4$, confidence $\geq85\%$ $\to$ \textbf{accept}.
  \item[--] Both scores $\geq4$, confidence $<85\%$ $\to$ \textbf{human review}.
  \item[--] A score $<4$ $\to$ \textbf{regenerate} (round 1) / \textbf{discard} (round 2).
\end{plist}
Output ONLY JSON: \texttt{what\_clip\_shows}, gate results, \texttt{timeline\_score}, \texttt{caption\_score}, \texttt{judge\_confidence\_percentage}, \texttt{verdict}, \texttt{regeneration\_feedback}, \pskip{}
\end{promptbox}
\caption{Prompt of the GPT-4o judge in round 1 (abridged; \pskip{} marks omitted text, and the full prompts are in the released code). The round-2 prompt is the same except that it is final: below-bar pairs are discarded instead of regenerated, no feedback is written, and a question mismatch (gate B) is sent to human review.}
\label{fig:judge_prompt}
\end{figure}

\section{Evaluation metrics}
\label{suppl:eval_metrics}

\subsection{Implementation}
\label{suppl:metric_pseudocode}

The pseudo-codes for the implementation of the merged IoU and Boundary Jaccard metrics described in Section~\ref{subsec:eval} are provided in Algorithm~\ref{algo:merged_iou} and Algorithm~\ref{algo:boundary_jaccard}, respectively.
\begin{algorithm}[t]
\caption{Merged IoU}
\label{algo:merged_iou}
\begin{algorithmic}[1]
\Require Predicted steps $P_v=\big((a_{v}^{(k)},b_{v}^{(k)},c_{v}^{(k)})\big)_{1\leqslant k \leqslant n_{v}}$ and GT steps $G_v=\big((\bar a_{v}^{(k)},\bar b_{v}^{(k)},\bar c_{v}^{(k)})\big)_{1\leqslant k \leqslant m_{v}}$ for every clip $v \in \{1,\dots,N\}$.
\Ensure Merged IoU ($\mathrm{mIoU}$)
\Statex
\Function{ClipMergedIoU}{$P, G$}
    \If{$P = \emptyset$ \textbf{or} $G = \emptyset$}
        \State \Return $0$
    \EndIf
    \If{$|P| = |G|$}
        \State \Return $\frac{1}{|P|} \sum_{k=1}^{|P|} IoU([a_{v}^{(k)}, b_{v}^{(k)}], [\bar a_{v}^{(k)}, \bar b_{v}^{(k)}])$
    \EndIf
    \Statex \textit{\# Define reference and fine-grained lists of steps:}
    \State $(R, F) \gets (P, G)$ \textbf{if} $|P| < |G|$ \textbf{else} $(G, P)$
    \State $n \gets |R|$, \quad $m \gets |F|$
    \Statex \textit{\# Determine optimal partition of $F$ with dynamic programming:}
    \State $D[k][j] \gets -\infty$ for all $k \in \{0,\dots,n\}$, $j \in \{0,\dots,m\}$; \quad $D[0][0] \gets 0$
    \For{$k \gets 1$ \textbf{to} $n$}
        \For{$j \gets k$ \textbf{to} $m - n + k$}
            \For{$j' \gets k-1$ \textbf{to} $j-1$}
                \State $\hat{f} \gets [f_{j'+1}^{\text{start}}, f_j^{\text{end}}]$
                \State $D[k][j] \gets \max\big(D[k][j],\, D[k-1][j'] + IoU(r_k, \hat{f})\big)$
            \EndFor
        \EndFor
    \EndFor
    \State \Return $D[n][m] / n$
\EndFunction
\Statex
\State $\mathrm{mIoU} \gets \frac{1}{N} \sum_{v=1}^{N} \Call{ClipMergedIoU}{P_v, G_v}$
\end{algorithmic}
\end{algorithm}

\begin{algorithm}[h]
\caption{Boundary Jaccard score ($J_\tau$)}
\label{algo:boundary_jaccard}
\begin{algorithmic}[1]
\Require Predicted and GT step lists $P_v$ and $G_v$ of every clip $v \in \{1,\dots,N\}$,
         sorted by start time; tolerance $\tau$ (in seconds)
\Ensure Boundary Jaccard score $J_\tau$
\Function{ClipBoundaryJaccard}{$P, G, \tau$}
    \If{$P = \emptyset$ \textbf{or} $G = \emptyset$}
        \State \Return $0$
    \EndIf
    \State $n \gets |P|$, \quad $m \gets |G|$
    \Statex \textit{\# Predicted boundaries}
    \State $B \gets \big(a^{(1)}, b^{(1)}, b^{(2)}, \dots, b^{(n)}\big)$
    \Statex \textit{\# GT boundaries}
    \State $\bar B \gets \big(\bar a^{(1)}, \bar b^{(1)}, \bar b^{(2)}, \dots, \bar b^{(m)}\big)$
    \Statex \textit{\# x: number of paired boundaries}
    \State $i \gets 1$, \quad $j \gets 1$, \quad $x \gets 0$
    \While{$i \leqslant n+1$ \textbf{and} $j \leqslant m+1$}
        \If{$|B_i - \bar B_j| \leqslant \tau$}
            \State $x \gets x + 1$, \quad $i \gets i + 1$, \quad $j \gets j + 1$
        \ElsIf{$B_i < \bar B_j$}
            \State $i \gets i + 1$
        \Else
            \State $j \gets j + 1$
        \EndIf
    \EndWhile
    \State \Return $x \,/\, \big((n+1) + (m+1) - x\big)$
\EndFunction
\Statex
\State $J_\tau \gets \frac{1}{N} \sum_{v=1}^{N} \Call{ClipBoundaryJaccard}{P_v, G_v, \tau}$
\end{algorithmic}
\end{algorithm}

\subsection{Trivial baselines}
\label{suppl:trivial_baselines}
We test three trivial baselines to determine which evaluation metrics are indicating degenerate outputs:
\begin{itemize}
    \item \textbf{Single-step:} a \emph{single step} covers the whole clip from start to end.
    \item \textbf{Uniform:} each clip is segmented into $k$ steps of equal lengths. We set $k=4$ as the rounded mean number of steps of \textit{MedInstruct10K}.
    \item \textbf{Oracle uniform:} same as \emph{uniform}, except that $k$ is set to the number of GT steps $m_v$.
\end{itemize}

\noindent To assess how well captions without specific contents score on the captioning metrics, we assign the generic caption ``Perform the next step of the procedure.'' to all trivial steps. Results are reported in Table~\ref{tab:trivial_baselines}.

\begin{table*}[h]
\centering
\caption{Trivial baselines on the \textit{MedInstructBench} benchmark, compared with our SFT+GRPO 7B model (A+V).}
\label{tab:trivial_baselines}
\resizebox{\linewidth}{!}{%
\begin{tabular}{l cccc cc ccc}
\toprule
& \multicolumn{4}{c}{Temporal grounding} & \multicolumn{2}{c}{Granularity} & \multicolumn{3}{c}{Captioning} \\
\cmidrule(lr){2-5} \cmidrule(lr){6-7} \cmidrule(lr){8-10}
Prediction & IoU $\uparrow$ & mIoU $\uparrow$ & $J_{1}$ $\uparrow$ & $J_{3}$ $\uparrow$ & $\Delta$ $\rightarrow 0$ & $\Delta_a$ $\downarrow$ & BLEU-4 $\uparrow$ & ROUGE-L $\uparrow$ & BERTScore $\uparrow$ \\
\midrule
Single step & 0.203 & \textbf{1.000} & 0.415 & 0.415 & $-$3.83 & 3.83 & 0.022 & 0.175 & 0.886 \\
Uniform, $k=4$ & 0.271 & 0.674 & 0.355 & 0.477 & $-$0.83 & 2.06 & 0.017 & 0.156 & 0.877 \\
Uniform, $k=m_v$ (oracle) & 0.474 & 0.474 & 0.388 & 0.548 & \textbf{0.00} & \textbf{0.00} & 0.015 & 0.150 & 0.874 \\
\midrule
SFT+GRPO 7B (Ours) & \textbf{0.562} & 0.802 & \textbf{0.551} & \textbf{0.650} & $-$1.38 & 1.71 & \textbf{0.129} & \textbf{0.422} & \textbf{0.925} \\
\bottomrule
\end{tabular}%
}
\end{table*}

\noindent On the one hand, single step reaches a perfect mIoU, since merging all GT steps always recovers the whole clip, but scores lower on $\Delta_a$ and $J_\tau$, which count its missing internal boundaries. On the other hand, the oracle uniform split has a perfect granularity by construction, but both it and the uniform baselines have a low boundary precision. No trivial prediction is competitive on all three dimensions at once, and our model outperforms all of them on every metric except those they are designed to game (mIoU for the single step, $\Delta$ and $\Delta_a$ for the oracle).

\noindent The generic caption, which carries no information about the clip, provides an estimation of a lower bound for the captioning metrics. This lower bound estimate is far from zero for the embedding-based BERTScore (0.886 for the single step, above ChronusOmni, TimeChat-Captioner and MedGRPO, Table~\ref{tab:main_results}), and sizeable for ROUGE-L (0.175), which indicates that the generic sentence shares frequent words with most GT captions. Captioning scores should therefore be interpreted relative to this lower bound estimate rather than to zero.

\noindent It should be noted that the related literature has shown that n-gram- and embedding-based metrics correlate imperfectly with human judgement~\cite{anderson2016-spice, kilickaya2017, he2023}, which is for instance illustrated by the high BERTScore of the trivial baseline captions. LLM-as-a-judge evaluation correlates better with human ratings~\cite{liu2023-geval,chan2023-clair}, but were not used for our benchmark for two reasons: our GT captions were themselves mostly written by LLMs, which exposes judges of the same model families to self-preference bias~\cite{panickssery2024}, and metrics based on closed models are not reproducible over time.

\subsection{Time-matched IoU}
\label{suppl:time_matched}
The IoU evaluation metric introduced in Sec.~\ref{subsec:eval} is computed after Hungarian matching of predicted and GT steps on caption similarity (BERTScore). Consequently, a step is only credited for its timing if the caption describes the same action. This can penalise models outputting captions that differ in style from the GT (\eg longer, descriptive or third-person captions). To separate both effects, we additionally report a \emph{time-matched IoU} (IoU$_t$), computed with the same formula but with the Hungarian matching performed on the pairwise temporal IoU of the steps instead (Table~\ref{tab:time_matched}), \ie the best achievable IoU for the predicted segmentation, regardless of its captions.

\begin{table}[h]
\centering
\caption{Caption-matched IoU and time-matched IoU (IoU$_t$) on \textit{MedInstructBench}. The rank of each method is provided in parentheses.}
\label{tab:time_matched}
\resizebox{\linewidth}{!}{%
\begin{tabular}{lc cc}
\toprule
Method & Input & IoU $\uparrow$ & IoU$_t$ $\uparrow$ \\
\midrule
Qwen2.5-Omni-7B (base) & A+V & 0.118 (9) & 0.242 (9) \\
Cascade Qwen2.5-7B & T & 0.314 (4) & 0.468 (7) \\
Cascade Qwen3-32B & T & 0.348 (3) & 0.500 (5) \\
TRACE & V & 0.211 (8) & 0.475 (6) \\
ChronusOmni & A+V & 0.281 (6) & 0.559 (3) \\
TimeChat-Captioner & A+V & 0.310 (5) & 0.468 (8) \\
MedGRPO & V & 0.265 (7) & 0.513 (4) \\
\midrule
SFT 7B (Ours) & A+V & 0.516 (2) & 0.668 (2) \\
SFT+GRPO 7B (Ours) & A+V & \textbf{0.562} (1) & \textbf{0.704} (1) \\
\bottomrule
\end{tabular}%
}
\end{table}

\noindent Our Qwen2.5-Omni-7B fine-tuned models rank first on both variants of the IoU. Among the baselines, however, the ranking changes substantially (Spearman $\rho=0.21$ between both IoUs over the seven baselines), On the one hand, ChronusOmni moves from the sixth to the third place, as its segmentation capabilities are better than its captioning ones (ROUGE-L of 0.161, the lowest of all methods). On the other hand, TimeChat-Captioner drops from the fifth to the eighth place, as its strong over-segmentation ($\Delta=+5.53$) limits the overlap of even its best temporally matched steps. Both IoU variants are  complementary: IoU measures whether the right steps are found at the right time, whereas IoU$_t$ isolates the quality of the temporal segmentation (which is also covered by the Boundary Jaccard score).

\subsection{Granularity-aware captioning metric}
\label{suppl:semantic_granularity}
Since captioning metrics are averaged over the $\min(n_v,m_v)$ matched steps only, unmatched predicted or GT steps are ignored. An over-segmented prediction is therefore never penalised for its extra steps, and even benefits from them, since more candidates increase the chance of finding a caption similar to each GT step. To account for unmatched steps, we test a variant of captioning metrics that weights the caption score of each clip by its granularity ratio $w_v=\min(n_v,m_v)/\max(n_v,m_v)\in[0,1]$, which equals 1 when both lists have the same number of steps:
\begin{equation}
\Psi^{(w)}_{global} = \frac{1}{N} \sum_{v=1}^{N} \frac{\min(n_v,m_v)}{\max(n_v,m_v)}\cdot\frac{1}{\vert\mathcal{M}_v\vert}\sum_{(i,j)\in \mathcal{M}_v}\Psi(c_v^{(i)},\bar c_v^{(j)}).
\end{equation}
This is equivalent to averaging the caption scores over all $\max(n_v,m_v)$ steps of the finer list, with a score of zero for its unmatched steps. Metric values are shown in Table~\ref{tab:semantic_granularity}.

\begin{table}[h]
\centering
\caption{Captioning metrics without and with granularity weighting ($w$) on \textit{MedInstructBench}, with the rank of each method in parentheses. $\bar w$: mean granularity ratio.}
\label{tab:semantic_granularity}
\resizebox{\linewidth}{!}{%
\begin{tabular}{lc c cccc}
\toprule
Method & Input & $\bar w$ $\uparrow$ & ROUGE-L $\uparrow$ & ROUGE-L$^{(w)}$ $\uparrow$ & BLEU-4$^{(w)}$ $\uparrow$ & BERTScore$^{(w)}$ $\uparrow$ \\
\midrule
Qwen2.5-Omni-7B (base) & A+V & 0.582 & 0.306 (5) & 0.208 (5) & 0.051 (5) & 0.533 (4) \\
Cascade Qwen2.5-7B & T & 0.540 & 0.448 (2) & 0.250 (4) & 0.093 (3) & 0.502 (7) \\
Cascade Qwen3-32B & T & 0.567 & \textbf{0.479} (1) & 0.280 (3) & \textbf{0.115} (1) & 0.529 (6) \\
TRACE & V & 0.487 & 0.239 (6) & 0.116 (6) & 0.017 (6) & 0.434 (8) \\
ChronusOmni & A+V & 0.691 & 0.161 (9) & 0.111 (7) & 0.013 (8) & 0.597 (3) \\
TimeChat-Captioner & A+V & 0.603 & 0.183 (8) & 0.108 (8) & 0.014 (7) & 0.530 (5) \\
MedGRPO & V & 0.441 & 0.195 (7) & 0.085 (9) & 0.011 (9) & 0.387 (9) \\
\midrule
SFT 7B (Ours) & A+V & 0.718 & 0.397 (4) & 0.285 (2) & 0.082 (4) & 0.662 (2) \\
SFT+GRPO 7B (Ours) & A+V & \textbf{0.730} & 0.422 (3) & \textbf{0.306} (1) & 0.094 (2) & \textbf{0.675} (1) \\
\bottomrule
\end{tabular}%
}
\end{table}

\noindent With granularity weighting, our SFT+GRPO model ranks first on ROUGE-L and BERTScore, and second on BLEU-4 behind the Qwen3-32B cascade. The cascades, which rank first and second on unweighted ROUGE-L, lose most of their advantage, as their predictions have about twice as many steps as the GT on average. Our models have the highest granularity ratio of all methods, \ie their numbers of steps are the closest to the GT.

\section{Implementation details}
\label{suppl:implementation}

\subsection{Prompt}
\label{suppl:prompt}

The same prompt is used for SFT, GRPO and inference of all our models, as well as for the zero-shot Qwen2.5-Omni baselines. It is derived from the instructions used to generate the training annotations, and follows the step protocol of Sec.~\ref{subsec:task}. It consists of a system message and a user message, which are given in Fig.~\ref{fig:inference_prompt} for audio-visual inputs. The clip bounds are given relative to the start of the clip: \pslot{start} is always \texttt{00:00} and \pslot{end} is the clip duration (MM:SS). The predicted timestamps are shifted back to the full video after parsing, so that they can be compared with the GT.

\begin{figure*}[t]
\centering
\begin{promptbox}{Prompt of our models (audio-visual inputs)}
\psub{System message}
You are an expert Health \& Medical Video Data Creator. Your task is to generate the ``Ground Truth'' step segmentation (timelines and captions) for health-related instructional videos.

You analyze the video BOTH visually AND acoustically. The video clip you receive is the absolute source of truth for both step content and step timing.

\textbf{Output Schema:} You must output ONLY valid JSON in the exact format below. Do not include markdown formatting, code fences, or any commentary outside the JSON.\\[1pt]
\texttt{\{"steps\_list": [\{"step\_caption": "string", "step\_caption\_start": "MM:SS", "step\_caption\_end": "MM:SS"\}]\}}
\psub{User message}
Instruction: Your goal is to generate a comprehensive, step-by-step guide to answer the question: \textbf{``\pslot{question}''}. You must perform a multi-step analysis to derive the Ground Truth from the provided video. Analyze the video clip BOTH visually AND acoustically.

\textbf{Input Context:}
\begin{plist}
  \item \textbf{The Question:} ``\pslot{question}''
  \item \textbf{Video Clip:} A pre-trimmed clip that runs from \pslot{start} to \pslot{end}. This entire clip is the relevant segment --- there is no preamble before it and no postscript after it. The first frame is \pslot{start} and the last frame is \pslot{end}. The video clip is the \textbf{Absolute Source of Truth} for content and timing. Do NOT reference any time outside [\pslot{start}, \pslot{end}].
\end{plist}

\textbf{Execution Workflow:}
\begin{plist}
  \item \textbf{Video Verification:} Watch the entire video clip from \pslot{start} to \pslot{end}. Identify where step transitions occur to answer the question.
  \item \textbf{Caption Generation:} Generate the step caption for each verified step segment.
  \begin{itemize}[label=--, leftmargin=*, itemsep=0pt, topsep=0pt, parsep=0pt]
    \item Ensure the caption matches the action shown \textit{exactly} in that time range; if the instruction is only spoken or shown as on-screen text, caption that instruction.
    \item Use clear, concise, \textbf{imperative natural language} with correct health/medical terminology where applicable.
    \item Caption the instruction itself in \textbf{one succinct imperative sentence}. Explanations, reasons or contextual information may be left out.
  \end{itemize}
\end{plist}

\textbf{Definition of a ``Well-Formed Step'' (apply strictly):} A step is one instruction of the procedure: it directs one sub-goal and can be stated as a \textbf{single, clear, imperative sentence}.
\begin{plist}
  \item \textbf{Atomic Instruction:} Each step is exactly ONE instruction. If a time range contains actions that would each need their own imperative sentence, they are SEPARATE steps --- split them, even if each is brief or they are closely related.
  \item \textbf{Do Not Merge Distinct Instructions:} Never bundle multiple distinct instructions into one step, and never skip a distinct instruction because it is short.
  \item \textbf{Repetitions, Sides and Items:}
  \begin{itemize}[label=--, leftmargin=*, itemsep=0pt, topsep=0pt, parsep=0pt]
    \item Performing the same action on a DIFFERENT body side or a DIFFERENT item (the other leg, the other arm, the next strap, the next finger) is a SEPARATE step.
    \item Uninterrupted, consecutive repetitions of the identical action in place (breathing cycles, a continuous run of compressions, repeated stirring) are ONE step.
    \item If a repetition sequence is interrupted by any other action, the interruption and the resumed repetitions are SEPARATE steps.
  \end{itemize}
  \item \textbf{Any Modality Counts:} An instruction of the procedure is a step whether it is performed on screen, spoken, or shown as on-screen text.
  \item \textbf{Step Onset:} A step begins at the \textbf{first} moment it appears in any modality --- when it is first announced or spoken, first shown as on-screen text, or first performed, whichever comes earliest. It ends where the next step begins.
  \item \textbf{Strict Continuity:}
  \begin{itemize}[label=--, leftmargin=*, itemsep=0pt, topsep=0pt, parsep=0pt]
    \item Start time of Step N must EXACTLY equal end time of Step N-1 (no gaps, no overlaps).
    \item First step MUST start exactly at \pslot{start}.
    \item Last step MUST end exactly at \pslot{end}.
  \end{itemize}
  \item \textbf{Content That Is Not a Step:} Speech or on-screen text that does not provide any new instruction is NOT a separate step. This includes explanations, reasons, tips, warnings, conditions (``if it hurts, \ldots''), optional alternatives (``you can also \ldots''), and parameters for the current instruction (how long to hold, how many repetitions). It belongs to the step it refers to. An optional alternative becomes its own step only if it is also carried out as a separate action. Content not related to any action (a greeting, an introduction, a closing remark) belongs to the step that follows it, or to the last step at the end of the clip.
\end{plist}
Produce output EXACTLY in the defined JSON structure.
\end{promptbox}
\caption{Prompt of our models for audio-visual inputs (full text), used for SFT, GRPO and inference, and for the zero-shot Qwen2.5-Omni baselines. \pslot{question} is the question of the clip; \pslot{start} is always 00:00 and \pslot{end} is the clip duration (MM:SS). The audio-only and video-only variants are described in Sec.~\ref{suppl:prompt}.}
\label{fig:inference_prompt}
\end{figure*}

\paragraph{Audio-only and video-only variants.} For the modality ablation (Sec.~\ref{suppl:modality_ablation}), the prompt only refers to what the given modality can perceive. All other sentences are unchanged.
\begin{itemize}[leftmargin=*,itemsep=0pt,topsep=2pt]
    \item \textbf{System message.} The second paragraph becomes \ptext{``You analyze the audio track of the video acoustically; you do not see the video frames. The audio clip you receive is the absolute source of truth for both step content and step timing.''} (audio-only), or \ptext{``You analyze the video visually; you do not hear its audio track. The video clip you receive is the absolute source of truth for both step content and step timing.''} (video-only).
    \item \textbf{Audio-only user message.} \ptext{``video''} becomes \ptext{``audio''} in the instruction (\ptext{``Analyze the audio clip acoustically''}); the input is described as \ptext{``A pre-trimmed clip of the video's audio track that runs from \pslot{start} to \pslot{end}''}, which \ptext{``starts at \pslot{start} and ends at \pslot{end}''}; the first workflow item is \ptext{``\textbf{Audio Verification:} Listen to the entire audio clip \ldots''}; the caption must match \ptext{``the instruction given \textit{exactly} in that time range''}. Rules 4, 5 and 7 become: \ptext{``\textbf{Spoken Instructions Count:} An instruction of the procedure is a step as soon as it is spoken, even if it is not described as being performed.''}, \ptext{``A step begins at the \textbf{first} moment it is announced or spoken.''}, and \ptext{``Speech that does not provide any new instruction \ldots''}.
    \item \textbf{Video-only user message.} The instruction reads \ptext{``Analyze the video clip visually''}; the caption rule reads \ptext{``if the instruction is only shown as on-screen text, caption that instruction''}. Rules 4, 5 and 7 become: \ptext{``\textbf{On-Screen Text Counts:} An instruction of the procedure is a step whether it is performed on screen or shown as on-screen text.''}, \ptext{``A step begins at the \textbf{first} moment it appears on screen --- when it is first shown as on-screen text or first performed, whichever comes earliest.''}, and \ptext{``On-screen text that does not provide any new instruction \ldots Content not related to any action (a title, an introduction, a closing scene) \ldots''}.
\end{itemize}

\subsection{SFT training hyper-parameters}
\label{suppl:sft_parameters}

SFT minimises the next-token cross-entropy on the completion tokens only (the JSON list of GT steps with clip-relative timestamps, Sec.~\ref{suppl:prompt}), with the prompt tokens masked. LoRA is applied to the attention and MLP projections of every layer of the LLM (thinker), and to the attention projections of every layer of the audio encoder with a 10$\times$ lower learning rate for the inputs with audio. The vision encoder and the audio projector remain frozen in all cases. We sample frames at 0.2\,fps, which keeps the input of every training and test clip within the context length of the model (32{,}768 tokens) for training and inference. The hyper-parameters of the 7B models are listed in Table~\ref{tab:sft_parameters}.

\begin{table}[h]
\centering
\caption{SFT hyper-parameters of the Qwen2.5-Omni-7B models.}
\label{tab:sft_parameters}
\resizebox{\linewidth}{!}{%
\begin{tabular}{l HHH}
\toprule
& A+V & A & V \\
\midrule
Training samples (MedInstruct10K) & 10{,}432 & 10{,}432 & 10{,}441 \\
LLM LoRA rank / $\alpha$ / dropout & \hpall{64 / 64 / 0.05} \\
Audio encoder LoRA rank / $\alpha$ & 64 / 128 & 64 / 128 & -- (frozen) \\
Learning rate (LLM / audio encoder) & $10^{-4}$ / $10^{-5}$ & $10^{-4}$ / $10^{-5}$ & $10^{-4}$ / -- \\
Optimiser & \hpall{AdamW, no weight decay, gradient clipping 1.0} \\
Schedule & \hpall{cosine, 5\% linear warm-up} \\
Epochs / steps & 3 / 2{,}088 & 3 / 2{,}088 & 3 / 2{,}091 \\
Effective batch size & \hpall{15 (1 per GPU $\times$ 3 GPUs $\times$ 5 accumulation steps)} \\
Video frame rate & 0.2 fps & -- & 0.2 fps \\
Max.\ input length (longer samples skipped) & \hpall{32{,}768 tokens} \\
Precision / parallelism & \hpall{bf16, FlashAttention-2, gradient checkpointing, DeepSpeed ZeRO-2} \\
Hardware & \hpall{3$\times$ NVIDIA H100 PCIe (80\,GB)} \\
Training time & 14.8\,h & 4.6\,h & 11.4\,h \\
\bottomrule
\end{tabular}%
}
\end{table}

\noindent Segment annotations that end at most 2\,s after the end of the audio track (due to a rounding artefact of the annotations that concerns 545 training clips) are clamped to the track end, together with their steps. 9 clips have audio track either missing or too short, and are therefore skipped for the inputs with audio.

\noindent The A+V 3B model is trained with the exact same hyper-parameters of Table~\ref{tab:sft_parameters}, but on a single NVIDIA RTX PRO 6000 Blackwell Max-Q (96\,GB) with 15 accumulation steps (effective batch size of $1 \times 15=15$). An SFT training run takes 17.2\,h on this hardware.

\subsection{GRPO training hyper-parameters}
\label{suppl:grpo_parameters}

GRPO starts from the merged SFT model of the same modality, which is also used as the reference policy $\pi_{ref}$ of the KL term (the GRPO LoRA adapter is disabled to compute it). A new LoRA adapter is trained on the LLM only, with both encoders frozen. As in SFT, we train our models in a thinking-free manner, i.e. the completions contain the JSON list of steps only, without a reasoning trace before the answer. Past related work on video temporal grounding showed that GRPO without reasoning outperforms its thinking-based counterpart while training about twice as fast~\cite{zhang2025-timelens}. Besides our training annotations not containing any reasoning traces, omitting them keeps the cost of sampling $K=8$ completions per prompt manageable. Finally, training samples with a single GT step are removed (506 of the 10{,}441 training clips), since a single step spanning the whole clip then trivially obtains the maximal temporal and granularity rewards, which would encourage under-segmentation. The hyper-parameters are listed in Table~\ref{tab:grpo_parameters}.

\begin{table}[h]
\centering
\caption{GRPO hyper-parameters of the Qwen2.5-Omni-7B models.}
\label{tab:grpo_parameters}
\resizebox{\linewidth}{!}{%
\begin{tabular}{l HHH}
\toprule
& A+V & A & V \\
\midrule
Training samples (after filtering) & 9{,}867 & 9{,}926 & 9{,}876 \\
Initial policy / reference model & \hpall{SFT model of the same modality} \\
LLM LoRA rank / $\alpha$ / dropout & \hpall{64 / 128 / 0.05} \\
Group size $K$ & \hpall{8} \\
Sampling temperature / max.\ completion length & \hpall{1.0 / 2{,}048 tokens} \\
KL coefficient $\beta$ & \hpall{0.04} \\
Reward weights $\alpha_{temp}$ / $\alpha_{sem}$ / $\alpha_{step}$ & \hpall{0.7 / 0.2 / 0.1} \\
Timestamp correction decay $\lambda$ ($tIoU$, Sec.~\ref{sec:training}) & \hpall{2.0} \\
Granularity decay $\mu$ ($r_{step}$, Sec.~\ref{sec:training}) & \hpall{1.0} \\
Learning rate / schedule & \hpall{$10^{-5}$, cosine, 5\% linear warm-up} \\
Optimiser & \hpall{AdamW, no weight decay, gradient clipping 1.0} \\
Epochs / steps & 1 / 658 & 1 / 662 & 1 / 659 \\
Effective batch size & \hpall{15 prompts (1 per GPU $\times$ 3 GPUs $\times$ 5 accumulation steps)} \\
Video frame rate & 0.2 fps & -- & 0.2 fps \\
Max.\ clip duration & 300\,s & -- & 300\,s \\
Max.\ prompt length (longer samples skipped) & \hpall{12{,}288 tokens} \\
\quad share of skipped samples & 11\% & 0\% & 4.6\% \\
Random seed & \hpall{42} \\
Precision / parallelism & \hpall{bf16, FlashAttention-2, gradient checkpointing, DeepSpeed ZeRO-2} \\
Hardware & \hpall{3$\times$ NVIDIA H100 PCIe (80\,GB)} \\
Training time & 71.7\,h & 59.9\,h & 67.4\,h \\
\bottomrule
\end{tabular}%
}
\end{table}

\noindent The GRPO A+V 3B model is trained for 68\,h using the exact same hyper-parameters of Table~\ref{tab:grpo_parameters}, with the exception of the hardware and accumulation steps that are described in Sec.~\ref{suppl:sft_parameters}.

\subsection{Baseline hyper-parameters}
\label{suppl:baseline_parameters}

\textbf{Common protocol.} All baselines are evaluated in a zero-shot setting on the same test clips and with the same evaluation framework as our models. Each model only receives the answer clip (frames and, where applicable, audio between its start and end times), with timestamps relative to the clip start. The predicted times are clamped to the clip and shifted back to the full video, and predicted steps are not forced to be contiguous. Decoding is greedy for all models. For the state-of-the-art baselines, which were trained with their own instructions and output formats, we follow the official inference code of each model (frame sampling, resolution, chat template and output parser), and only raise the maximum number of generated tokens when the official value truncates long lists of steps. Their prompt was selected among three variants on the same 100 random test clips (seed 0):
\begin{itemize}
    \item \textbf{Native:} the native dense captioning instruction of each baseline model used in their respective study.
    \item \textbf{Native+question:} same as \emph{native}, preceded by \ptext{``This video answers the question: `\pslot{question}'.''}
    \item \textbf{Our own prompt} as defined in Sec.~\ref{suppl:prompt}.
\end{itemize}

\noindent The variant with the highest IoU was then used for the full test set, after making sure that it was also best or on par on the other temporal metrics. It can be noted that selection made on test clips favours the baselines. The settings of each model are summarised in Table~\ref{tab:baseline_parameters}.

\noindent \textbf{Native instructions.} The native instructions of each baseline are as follows:

\begin{itemize}
    \item \textbf{TRACE:} \ptext{``Examine the video and locate a number of events, stating their commencement and completion timestamps and a succinct explanation.''}
    \item \textbf{ChronusOmni:} \ptext{``Could you please detail the events that took place during different time segments in the video? List the events in the format: From second\{\} to second\{\}, event1. From second\{\} to second\{\}, event2. \ldots''}
    \item \textbf{TimeChat-Captioner:} \ptext{``Thoroughly describe everything in the video, capturing every detail. Include as much information from the audio as possible, and ensure that the descriptions of both audio and video are well-coordinated.''}
    \item \textbf{MedGRPO:} \ptext{``You are an expert in understanding procedural healthcare videos. This recording shows a medical instructional procedure. Identify all the instructional steps performed in the video. For each event: (1) start\_time, (2) end\_time, (3) description of this event.''}
\end{itemize}

\vspace{0.2 cm}

\noindent \textbf{Zero-shot Qwen2.5-Omni models.} The zero-shot base models and our fine-tuned models share the same inference code. They were used with our (modality-specific) prompt defined in Sec.~\ref{suppl:prompt}, frames at 0.2\,fps, greedy decoding with a repetition penalty of 1.2, at most 2{,}048 generated tokens, and JSON parsing of the output.

\noindent \textbf{ASR + LLM cascade.} Each test video is transcribed once with WhisperX~\cite{bain2023-whisperx} (Whisper large-v3, float16, pyannote voice activity detection and wav2vec2 word alignment). For each clip, the transcript is cropped to the clip (words whose midpoint lies inside it) and given with clip-relative timestamps. Clips without speech receive the placeholder \ptext{``(no speech detected in this section)''}. The LLM (Qwen2.5-7B-Instruct~\cite{qwen25-technicalreport} or Qwen3-32B~\cite{qwen3-technicalreport} with thinking mode disabled) receives a modified variant of our prompt, in which the system message states that the model only reads a timestamped transcript of the speech, and answers in a single call with the full JSON list of steps (greedy, at most 2{,}048 tokens).

\noindent The transcript variant of our prompt is the audio-only prompt presented in Sec.~\ref{suppl:prompt} with the following changes. The second paragraph of the system message becomes \ptext{``You analyze a timestamped transcript of the video's speech; you neither see nor hear the video. The transcript you receive is the absolute source of truth for both step content and step timing.''}. In the user message, the instruction reads \ptext{``\ldots derive the Ground Truth from the provided transcript. Analyze the timestamped transcript of the clip.''}; the input is described as \ptext{``\textbf{Transcript:} A timestamped transcript of the speech in a pre-trimmed clip that runs from \pslot{start} to \pslot{end}, given below. Timestamps are relative to the start of the clip. \ldots{} The transcript is the \textbf{Absolute Source of Truth} for content and timing. \ldots''}; and the first workflow item becomes \ptext{``\textbf{Transcript Verification:} Read the entire transcript from \pslot{start} to \pslot{end}. \ldots''}. The transcript is inserted after the input context, introduced by \ptext{``Transcript:''}, with one line per speech segment in the form \ptext{``[MM:SS - MM:SS] \pslot{text}''}. All rules of the step definition are those of the audio-only prompt.

\begin{table*}[t]
\centering
\small
\caption{Inference settings of the state-of-the-art baselines. All models use greedy decoding and receive the answer clip only. The optimal prompt variant was selected on 100 test clips (prompt descriptions in Sec.~\ref{suppl:baseline_parameters}, and ours in Sec.~\ref{suppl:prompt}).}
\label{tab:baseline_parameters}
\begin{tabularx}{\linewidth}{@{}l *{4}{>{\raggedright\arraybackslash}X}@{}}
\toprule
 & TRACE~\cite{guo2025-trace} & ChronusOmni~\cite{chen2025-chronusomni} & TimeChat-Captioner~\cite{yao2026-timechat} & MedGRPO~\cite{su2026-medgrpo} \\
\midrule
Checkpoint & \texttt{trace-ft-youcook2} & \texttt{ChronusOmni} & \texttt{TimeChat-}\allowbreak\texttt{Captioner-}\allowbreak\texttt{GRPO-7B} & \texttt{uAI-NEXUS-MedVLM-}\allowbreak\texttt{1.0a-7B-RL} \\
\addlinespace
Backbone & Mistral-7B + CLIP ViT-L/336 & Ola-7B (Qwen2.5-7B) & Qwen2.5-Omni-7B & Qwen2.5-VL-7B \\
\addlinespace
Video input & 128 uniform frames, padded to square & 64 uniform frames, \texttt{second\{t\}} tokens, any-res & 2\,fps, max.\ 160 frames, max.\ 297{,}920 pixels & 1\,fps, 8--48 visual tokens per frame \\
\addlinespace
Audio input & -- & 16\,kHz audio track of the clip, Whisper + BEATs encoders (30\,s chunks) & 16\,kHz audio track of the clip, Qwen2.5-Omni audio encoder, interleaved with the frames (2\,s chunks) & -- \\
\addlinespace
Max.\ tokens & 1{,}024 (official: 512) & 1{,}024 & 8{,}192 (official) & 1{,}024 (official: 256) \\
\addlinespace
Prompt & native + question & native & native & ours (video variant) \\
\addlinespace
Output parsing & official parser; $i$-th timestamp pair $\leftrightarrow$ $i$-th caption & regex on ``From second\{a\} to second\{b\}, \ldots'' & official JSON repair; caption = detailed segment caption & ``\pslot{s}--\pslot{e} seconds: \pslot{label}: \pslot{description}'' $\to$ caption = description \\
\bottomrule
\end{tabularx}
\end{table*}

\noindent \textbf{Notes.} Although TimeChat-Captioner is recommended for inputs of about one minute, we ran it on the \textit{MedInstructBench} clips as they are (up to 300\,s), and its longest outputs can reach the generation limit. MedGRPO answered in its own format even with our prompt, and its native variant scored lower on the selection clips. For TimeChat-Captioner, the native and question-augmented prompts are statistically indistinguishable ($\Delta$IoU = 0.007, p = 0.60, Wilcoxon), so we report the results obtained with the native prompt.

\section{Additional results}
\label{suppl:additional_results}

\subsection{Modality ablation}
\label{suppl:modality_ablation}
We carry out a modality ablation study by evaluating Qwen2.5-Omni-7B models trained and evaluated with audio-only or video-only inputs. Modality-specific models are trained and used for prediction with the modality-specific prompts introduced in Sec.~\ref{suppl:prompt}. Modality-specific training hyper-parameters are provided in Table~\ref{tab:sft_parameters} and Table~\ref{tab:grpo_parameters} for SFT and GRPO, respectively. Evaluation metrics are provided in Table~\ref{tab:modality_ablation}.

\begin{table*}[h]
\centering
\caption{Modality ablation on \textit{MedInstructBench} for Qwen2.5-Omni-7B. Input modalities: V = video, A = audio, A+V = audio and video.}
\label{tab:modality_ablation}
\resizebox{\linewidth}{!}{%
\begin{tabular}{llc cccc cc ccc}
\toprule
& & & \multicolumn{4}{c}{Temporal grounding} & \multicolumn{2}{c}{Granularity} & \multicolumn{3}{c}{Captioning} \\
\cmidrule(lr){4-7} \cmidrule(lr){8-9} \cmidrule(lr){10-12}
Training & Input & & IoU $\uparrow$ & mIoU $\uparrow$ & $J_{1}$ $\uparrow$ & $J_{3}$ $\uparrow$ & $\Delta$ $\rightarrow 0$ & $\Delta_a$ $\downarrow$ & BLEU-4 $\uparrow$ & ROUGE-L $\uparrow$ & BERTScore $\uparrow$ \\
\midrule
Base & V   & & 0.1614 & 0.4330 & 0.2555 & 0.3651 & \textbf{$-$0.4899} & 2.2913 & 0.0310 & 0.1969 & 0.8513 \\
Base & A   & & 0.0730 & 0.1754 & 0.1338 & 0.2006 & +1.4504 & 3.5385 & 0.0754 & 0.3125 & 0.7985 \\
Base & A+V & & 0.1183 & 0.2918 & 0.1772 & 0.2720 & +0.6302 & 2.9554 & 0.0717 & 0.3055 & 0.7985 \\
\midrule
SFT & V   & & 0.2922 & 0.6991 & 0.4004 & 0.5035 & $-$1.5360 & 1.9777 & 0.0425 & 0.2428 & 0.9013 \\
SFT & A   & & 0.5363 & 0.7872 & 0.5362 & 0.6396 & $-$1.3186 & 1.7239 & 0.1114 & 0.3960 & 0.9220 \\
SFT & A+V & & 0.5157 & 0.7697 & 0.4946 & 0.6090 & $-$1.3627 & 1.7325 & 0.1125 & 0.3973 & 0.9220 \\
\midrule
SFT+GRPO & V   & & 0.3027 & 0.7203 & 0.4068 & 0.5156 & $-$1.7756 & 2.0329 & 0.0469 & 0.2557 & 0.9030 \\
SFT+GRPO & A   & & \textbf{0.5627} & \textbf{0.8048} & \textbf{0.5681} & \textbf{0.6574} & $-$1.3034 & 1.7351 & \textbf{0.1306} & 0.4199 & 0.9249 \\
SFT+GRPO & A+V & & 0.5624 & 0.8021 & 0.5510 & 0.6498 & $-$1.3759 & \textbf{1.7092} & 0.1293 & \textbf{0.4216}& \textbf{0.9253} \\
\bottomrule
\end{tabular}%
}
\end{table*}

\noindent Results highlight two main trends: the video-only fine-tuned models notably underperform compared to the models leveraging audio inputs across all metrics, while the audio-only models perform on par with the models leveraging both audio and video after GRPO, and slightly better on the temporal metrics after SFT. These results underline the importance of the audio modality for dense captioning of instructional videos, where step instructions are usually provided verbally in our benchmark: speech covers a median of 88\% of the duration of the test clips, only 5 of the 1,974 clips contain no speech, and most steps start with a spoken instruction rather than visible action (78.7\% of step transitions as shown in Sec.~\ref{suppl:statistics}). It can be noted that GRPO A+V skipped 11\% of the training clips due to the input length limit against none for A, but SFT without such skipping shows the same trend. For the zero-shot models, the trend is reversed: with audio inputs, the base model more often fails to follow the output format (12.8\% of the clips against 5.3\% with video only, which obtain a score of 0) and over-segments the clips, which fine-tuning corrects.

\noindent Single-modality models outperforming their multimodal counterparts has been reported in the literature for omni LLMs, with several possible explanations being proposed. Among them are weaker modality encoders acting either as a bottleneck dragging down multimodal capabilities~\cite{chen2025-mmao} or leading the model to neglect specific modalities~\cite{zheng2025-modalitybias}, and conflicting information between modalities that confuses the model~\cite{zhang2025-robustmllm}. Qualitatively, we also observed that samples of \textit{MedInstructBench} often have either consecutive steps without any obvious change of scenery (e.g. a person simply providing multiple instructions orally, talking to the camera), or changes of scenery in the middle of a verbally communicated step (potential false positive boundary), which could explain the underperformance of video-only models on our benchmark.

\subsection{Reward ablation}
\label{suppl:reward_ablation}
To assess the contribution of the reward terms, we train Qwen2.5-Omni-7B (A+V) with GRPO after removing either the semantic or granularity (step-count) reward, or both of them ($\alpha_{sem}=0$, $\alpha_{step}=0$ or $\alpha_{sem}=\alpha_{step}=0$), with all other settings shown in Table~\ref{tab:grpo_parameters} being unchanged. Table~\ref{tab:reward_ablation} compares them with the SFT model and the GRPO model using the full reward.

\begin{table*}[h]
\centering
\caption{Reward ablation on \textit{MedInstructBench} for Qwen2.5-Omni-7B with audio-visual inputs.}
\label{tab:reward_ablation}
\resizebox{\linewidth}{!}{%
\begin{tabular}{llc cccc cc ccc}
\toprule
& & & \multicolumn{4}{c}{Temporal grounding} & \multicolumn{2}{c}{Granularity} & \multicolumn{3}{c}{Captioning} \\
\cmidrule(lr){4-7} \cmidrule(lr){8-9} \cmidrule(lr){10-12}
Training & Rewards & & IoU $\uparrow$ & mIoU $\uparrow$ & $J_{1}$ $\uparrow$ & $J_{3}$ $\uparrow$ & $\Delta$ $\rightarrow 0$ & $\Delta_a$ $\downarrow$ & BLEU-4 $\uparrow$ & ROUGE-L $\uparrow$ & BERTScore $\uparrow$ \\
\midrule
SFT & -- & & 0.5157 & 0.7697 & 0.4946 & 0.6090 & $-$1.3627 & 1.7325 & 0.1125 & 0.3973 & 0.9220 \\
\midrule
SFT+GRPO & $r_{temp}$, $r_{sem}$, $r_{step}$ & & 0.5624 & \textbf{0.8021} & \textbf{0.5510} & 0.6498 & $-$1.3759 & 1.7092 & \textbf{0.1293} & \textbf{0.4216} & \textbf{0.9253} \\
SFT+GRPO & $r_{temp}$, $r_{step}$ & & 0.5554 & 0.8003 & \textbf{0.5510} & 0.6489 & $-$1.4068 & 1.7229 & 0.1167 & 0.4038 & 0.9228 \\
SFT+GRPO & $r_{temp}$, $r_{sem}$ & & \textbf{0.5629} & 0.7967 & 0.5509 & \textbf{0.6526} & \textbf{$-$1.3232} & \textbf{1.6616} & 0.1273 & 0.4169 & 0.9247 \\
SFT+GRPO & $r_{temp}$ only & & 0.5572 & 0.8017 & 0.5488 & 0.6502 & $-$1.3673 & 1.7259 & 0.1129 & 0.4009 & 0.9221 \\
\bottomrule
\end{tabular}%
}
\end{table*}

\noindent The temporal reward alone accounts for the gains of GRPO over SFT in temporal grounding (IoU: $+0.042$, mIoU: $+0.032$, $J_1$: $+0.054$, $J_3$: $+0.041$, $p<10^{-25}$, Wilcoxon signed-rank test), and the three ablated models remain within $0.007$ of the full reward on all temporal metrics. On the one hand, the semantic reward accounts for most gains in captioning performances: without it, BLEU-4, ROUGE-L and BERTScore drop by $0.013$, $0.018$ and $0.0025$ ($p<10^{-25}$). On the other hand, removing the step-count reward does not degrade the granularity of the predictions. It even slightly reduces under-segmentation ($\Delta$: $-1.32$ against $-1.38$, $\Delta_a$: $1.66$ against $1.71$, $p\leq10^{-3}$), at the cost of small decreases in mIoU ($-0.005$, $p=0.03$) and in captioning (ROUGE-L: $-0.005$, $p<10^{-3}$). The higher undersegmentation when adding the step-count reward could be due to the granularity difference between \textit{MedInstruct10K} and \textit{MedInstructBench}: the former is undersegmented compared to the latter (1.02 less steps on average), and adding the step-count reward could lead to a closer alignment of the model predictions with the granularity levels of the training annotations. Additionally, the step-count weight used in our configuration is small ($\alpha_{step}=0.1$) which can lead to a limited effect of the reward on granularity levels. As each configuration was trained once, differences of this order may also partly reflect the variability between GRPO runs.

\subsection{Other ablations}
\label{suppl:other_ablations}

\noindent \textbf{SFT duration.} To assess whether the SFT stage could be shortened, we trained Qwen2.5-Omni-3B (A+V) with SFT for 1 epoch instead of 3, with all other settings of Table~\ref{tab:sft_parameters} unchanged. We additionally trained a GRPO model from this checkpoint with the settings of Table~\ref{tab:grpo_parameters}. Table~\ref{tab:sft_epochs} compares the evaluation metrics of models after both 1 and 3 SFT epochs.

\begin{table*}[b]
\centering
\caption{SFT duration ablation on \textit{MedInstructBench} for Qwen2.5-Omni-3B with audio-visual inputs.}
\label{tab:sft_epochs}
\resizebox{\linewidth}{!}{%
\begin{tabular}{llc cccc cc ccc}
\toprule
& & & \multicolumn{4}{c}{Temporal grounding} & \multicolumn{2}{c}{Granularity} & \multicolumn{3}{c}{Captioning} \\
\cmidrule(lr){4-7} \cmidrule(lr){8-9} \cmidrule(lr){10-12}
Training & SFT epochs & & IoU $\uparrow$ & mIoU $\uparrow$ & $J_{1}$ $\uparrow$ & $J_{3}$ $\uparrow$ & $\Delta$ $\rightarrow 0$ & $\Delta_a$ $\downarrow$ & BLEU-4 $\uparrow$ & ROUGE-L $\uparrow$ & BERTScore $\uparrow$ \\
\midrule
SFT & 1 & & 0.3904 & 0.6502 & 0.4025 & 0.5223 & \textbf{$-$1.0811} & 1.7295 & 0.1056 & 0.3777 & 0.8819 \\
SFT & 3 & & 0.4315 & 0.6979 & 0.4273 & 0.5461 & $-$1.2057 & \textbf{1.7021} & 0.1118 & 0.3932 & 0.9080 \\
\midrule
SFT+GRPO & 1 & & 0.4952 & 0.7603 & 0.4735 & 0.5961 & $-$1.4797 & 1.7543 & \textbf{0.1246} & 0.4142 & 0.9134 \\
SFT+GRPO & 3 & & \textbf{0.5164} & \textbf{0.7740} & \textbf{0.4990} & \textbf{0.6222} & $-$1.3967 & 1.7259 & 0.1243 & \textbf{0.4149} & \textbf{0.9136} \\
\bottomrule
\end{tabular}%
}
\end{table*}

\noindent After 1 epoch, the SFT model is significantly worse than after 3 epochs on all temporal grounding and captioning metrics (IoU: $-0.041$, mIoU: $-0.048$, $p<10^{-4}$ for all, Wilcoxon signed-rank test), and fails to produce outputs with valid format more often (61 clips against 6, which obtain a score of 0). GRPO corrects the output format (no invalid outputs in either case) and closes the gap in captioning ($p\geq0.17$), but not in temporal grounding: the model trained from the 1-epoch SFT checkpoint remains below on all temporal metrics (IoU: $-0.021$, $J_1$: $-0.026$, $J_3$: $-0.026$, $p<10^{-6}$) and under-segments slightly more ($\Delta$: $-1.48$ against $-1.40$, $p<10^{-4}$). A longer SFT stage therefore provides a better starting point for GRPO, which does not compensate for the shorter supervised training by itself.

\noindent \textbf{Inference frame rate.} We evaluate both the Qwen2.5-Omni-3B and Qwen2.5-Omni-7B SFT+GRPO models (A+V), trained at 0.2\,fps, with frames sampled at 1\,fps at inference. At this frame rate, the input of the longest clips exceeds the context length of the models (32{,}768 tokens): 1{,}550 clips could be processed at 1\,fps, 342 at 0.5\,fps, and 82 not at all. To perform a fair comparison, we evaluate the models only on the 1{,}550 clips that could be processed at 1\,fps. Evaluation metrics are shown in Table~\ref{tab:fps_ablation}. 

\begin{table*}[h]
\centering
\caption{Inference frame rate ablation on the 1{,}550 \textit{MedInstructBench} clips that fit in the context length at 1\,fps, for Qwen2.5-Omni-3B and 7B SFT+GRPO (A+V) trained at 0.2\,fps. The best performances for each model are in bold fonts.}
\label{tab:fps_ablation}
\resizebox{\linewidth}{!}{%
\begin{tabular}{llc cccc cc ccc}
\toprule
& & & \multicolumn{4}{c}{Temporal grounding} & \multicolumn{2}{c}{Granularity} & \multicolumn{3}{c}{Captioning} \\
\cmidrule(lr){4-7} \cmidrule(lr){8-9} \cmidrule(lr){10-12}
Model & Inference fps & & IoU $\uparrow$ & mIoU $\uparrow$ & $J_{1}$ $\uparrow$ & $J_{3}$ $\uparrow$ & $\Delta$ $\rightarrow 0$ & $\Delta_a$ $\downarrow$ & BLEU-4 $\uparrow$ & ROUGE-L $\uparrow$ & BERTScore $\uparrow$ \\
\midrule
3B & 0.2 & & \textbf{0.5533} & \textbf{0.7822} & \textbf{0.5513} & \textbf{0.6774} & \textbf{$-$1.0181} & \textbf{1.3355} & \textbf{0.1350} & \textbf{0.4287} & \textbf{0.9153} \\
3B & 1 & & 0.5087 & 0.7623 & 0.5192 & 0.6379 & $-$1.1865 & 1.4226 & 0.1290 & 0.4224 & 0.9144 \\
\midrule
7B & 0.2 & & \textbf{0.5930} & \textbf{0.8135} & \textbf{0.6078} & \textbf{0.6983} & $-$0.9723 & 1.3335 & \textbf{0.1392} & \textbf{0.4353} & \textbf{0.9271} \\
7B & 1 & & 0.5826 & 0.8035 & 0.5960 & 0.6928 & \textbf{$-$0.9535} & \textbf{1.3239} & 0.1387 & 0.4351 & 0.9269 \\
\bottomrule
\end{tabular}%
}
\end{table*}

\noindent Raising the frame rate significantly degrades all metrics for the 3B model (IoU: $-0.045$, $J_3$: $-0.040$, $p<10^{-17}$, Wilcoxon signed-rank test), with more under-segmentation ($\Delta$: $-1.19$ against $-1.02$, $p<10^{-21}$) and slightly lower captioning scores ($p<0.01$). It also leads to a slight degradation in performances of the 7B model for all metrics except granularity, with significant differences only for three of the four temporal metrics (IoU: $-0.010$, mIoU: $-0.010$, $J_1$: $-0.012$, $p<5\cdot 10^{-3}$). Denser frame sampling at inference therefore does not benefit a model trained at 0.2\,fps, which is also the only frame rate tested that fits all test clips in the context length.

\subsection{Qualitative examples}
\label{suppl:qualitative}
\begin{figure*}[t]
\centering
\includegraphics[width=\linewidth]{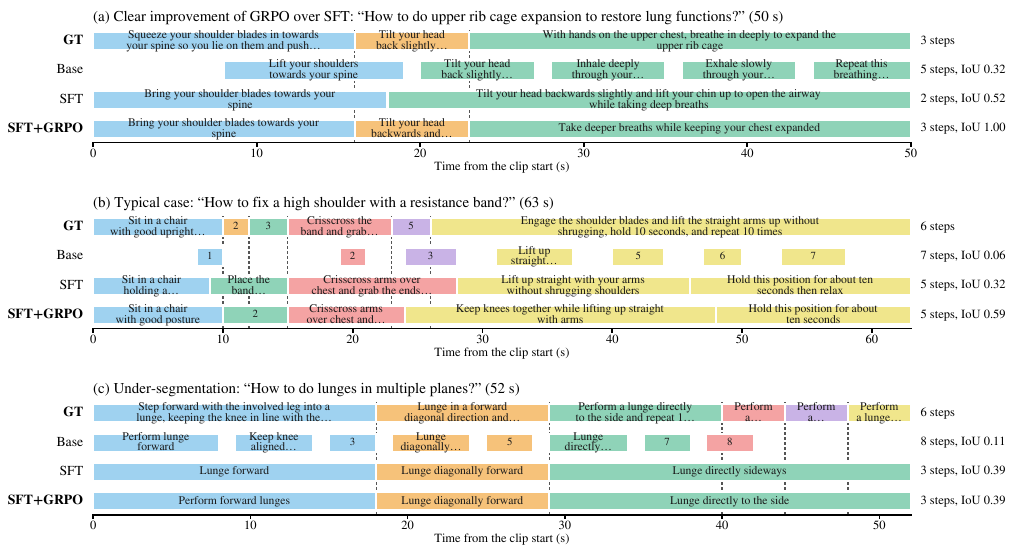}
\caption{Qualitative examples on \textit{MedInstructBench} (Qwen2.5-Omni-7B, A+V). Each GT step has its own colour; each predicted step takes the colour of the GT step it overlaps most. Dashed lines mark the GT boundaries; captions are truncated or replaced by the step number when they do not fit. (a)~SFT merges the last two steps; SFT+GRPO recovers the three steps with the GT boundaries. (b)~SFT and SFT+GRPO merge the two shortest GT steps (2 and 3\,s) with their neighbours, but SFT+GRPO places the other boundaries more accurately. (c)~The GT ends with a second cycle of forward, diagonal and side lunges (40--52\,s), annotated as separate steps since the repetition is interrupted by the other lunges; both fine-tuned models merge it into the side lunge. In all three cases, the base model leaves the beginning of the clip uncovered, leaves gaps between steps, and over-segments.}
\label{fig:qualitative}
\end{figure*}

\textbf{Example samples.} Fig.~\ref{fig:qualitative} shows three examples test clips with the predictions of Qwen2.5-Omni-7B (A+V) before fine-tuning, after SFT and after SFT+GRPO. They were selected to illustrate a clear improvement of GRPO over SFT, a typical case (SFT+GRPO IoU close to its median over the test set, 0.58) and the dominant failure mode, under-segmentation (SFT+GRPO predicts fewer steps than the GT for 58\% of the test clips, and more steps for 13\%).

\begin{figure*}[t]
\centering
\includegraphics[width=\linewidth]{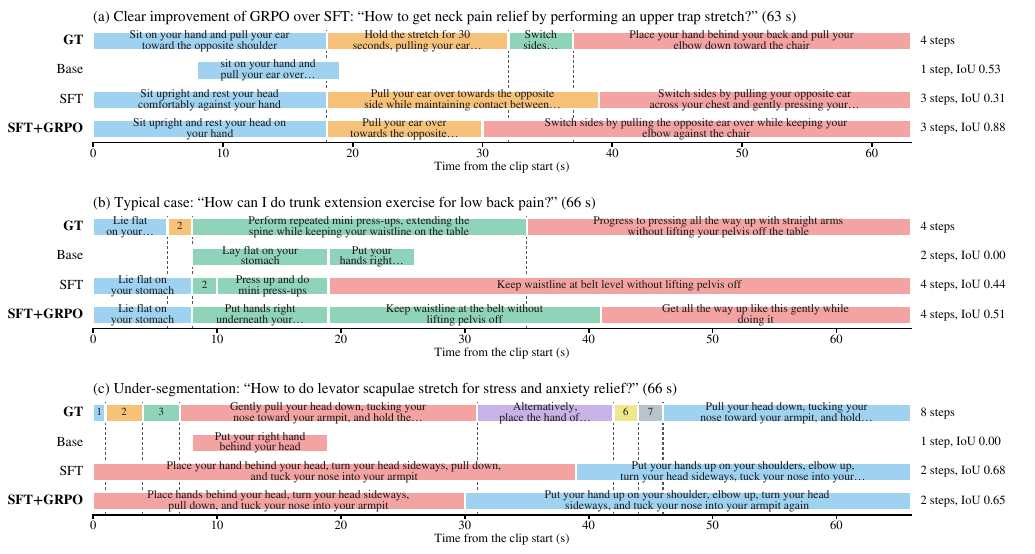}
\caption{Qualitative examples on \textit{MedInstructBench} (Qwen2.5-Omni-3B, A+V), shown as in Fig.~\ref{fig:qualitative}. (a)~SFT extends its second step over the hold and the switch of sides; SFT+GRPO places the boundaries close to the GT and only merges the short switch of sides. (b)~Both fine-tuned models predict the four GT steps, but SFT ends the press-ups much too early; SFT+GRPO places this boundary closer to the GT. (c)~The GT splits each of two variants of the stretch into four steps, most of them only 1--3\,s long; both fine-tuned models predict a single step per variant. In all three cases, the base model predicts one or two steps that cover only part of the clip.}
\label{fig:qualitative_3b}
\end{figure*}

\noindent Fig.~\ref{fig:qualitative_3b} shows three other test clips with the predictions of Qwen2.5-Omni-3B (A+V), selected with the same criteria: a clear improvement of GRPO over SFT, a typical case (SFT+GRPO IoU close to its median over the test set, 0.52) and under-segmentation, which is also the dominant failure mode at 3B (SFT+GRPO predicts fewer steps than the GT for 59\% of the test clips, and more steps for 13\%).

\begin{figure*}[p]
\centering
\includegraphics[width=\linewidth]{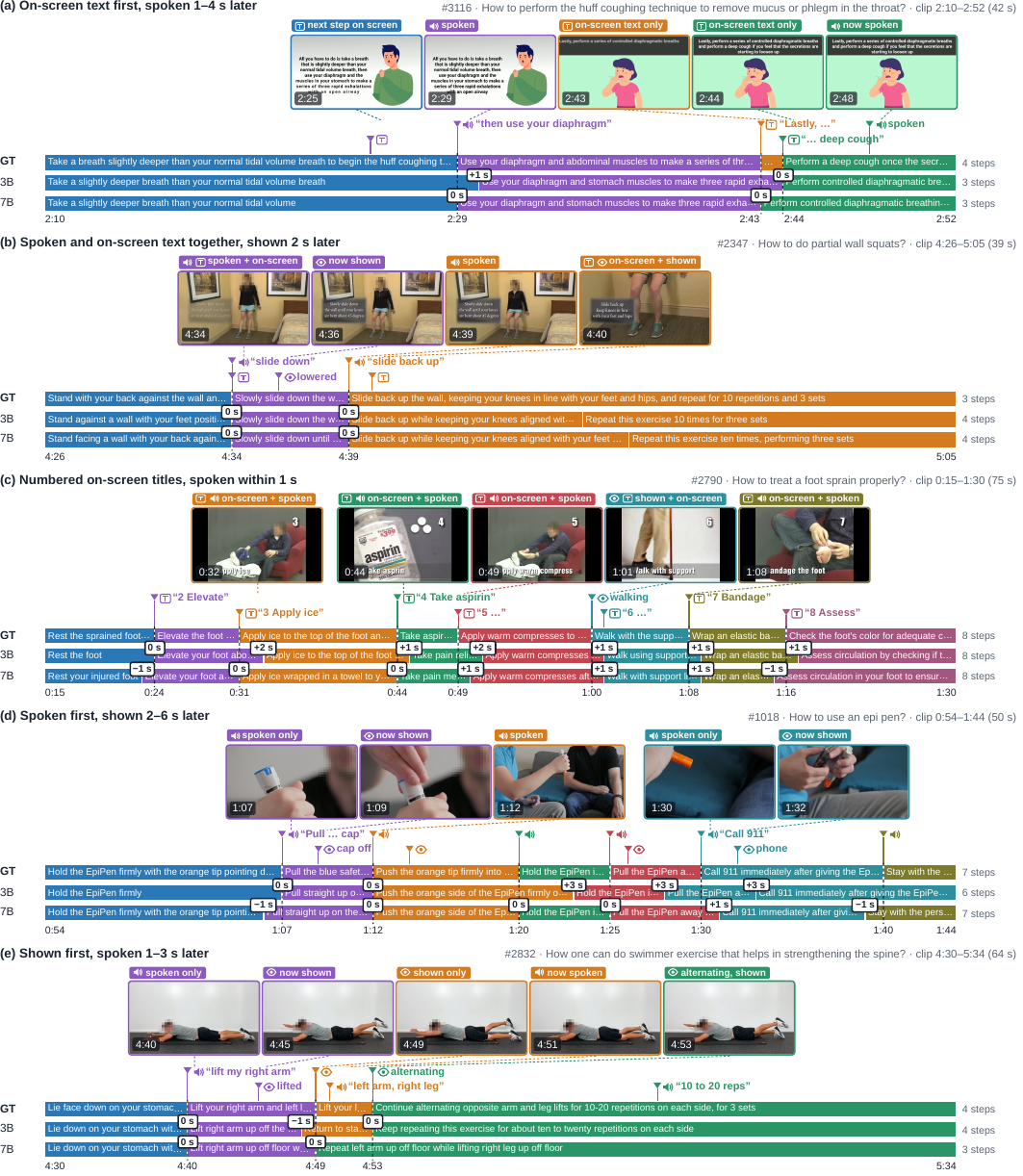}
\caption{Case study of onset modality, with the predictions of SFT+GRPO Qwen2.5-Omni-3B and -7B (A+V). Badges give the modalities in each frame; markers give when each modality appears; labels give the offset of a predicted boundary from the GT onset. (a)~Onset in on-screen text, spoken 1--4\,s later; both models follow the text. (b)~Onset in speech and text, performed 2\,s later; both models are exact. (c)~Onset in numbered titles with the narration; both models predict all eight steps. (d)~Onset in speech, performed 2--6\,s later; 7B follows the speech, while 3B lags by 3\,s on later steps. (e)~Onset in the action, spoken 1\,s later; 3B follows the action, while 7B merges the last two steps.}
\label{fig:onset_examples}
\end{figure*}

\noindent \textbf{Case study: onset modality.} A step's onset is the first time it appears in any modality, but the other modalities may follow seconds later. Fig.~\ref{fig:onset_examples} shows five such cases, grouped by the onset modality: on-screen text (a), speech together with text (b, c), speech (d), and the performed action (e).

\end{document}